\RequirePackage[T1]{fontenc}
\documentclass{IEEEtran}
\usepackage{microtype}
\usepackage{amsmath,amsfonts,amssymb}
\usepackage{array}
\usepackage{tabularx}
\newcolumntype{C}[1]{>{\centering\arraybackslash\hsize=#1\hsize}X}
\newcolumntype{Y}[1]{>{\raggedright\arraybackslash\hsize=#1\hsize}X}
\usepackage{booktabs}
\usepackage{stfloats}
\usepackage[nocheckfootnote,nocheckfloat]{flushend}
\usepackage{url}
\usepackage{graphicx}
\usepackage[nocompress]{cite}
\usepackage[table]{xcolor}
\usepackage{tikz}
\usetikzlibrary{shapes.geometric, arrows.meta, positioning, fit}
\usepackage[edges]{forest}
\usepackage[hidelinks]{hyperref}
\hypersetup{
  pdftitle={Model Compression and Inference Acceleration for Large Language Models: A Survey},
  pdfauthor={Weizhong Huang, Yuexiao Ma, Xiawu Zheng, Liujuan Cao, Rongrong Ji}
}

\definecolor{tree-pink}{HTML}{E1EFFB}
\definecolor{tree-green}{HTML}{FCE4CC}
\definecolor{tree-blue}{HTML}{D2F1EC}
\definecolor{tree-model-b}{HTML}{4D84B8}
\definecolor{tree-infer-b}{HTML}{3D9B92}
\definecolor{tree-sys-b}{HTML}{D4884A}
\definecolor{tree-root}{HTML}{1E4E79}
\definecolor{hidden-draw}{HTML}{64748B}

\tikzstyle{taxonomy-box}=[rectangle, draw=hidden-draw, text opacity=1, minimum height=1.5em, minimum width=5em, inner sep=2pt, align=left, fill opacity=.92]
\tikzstyle{section-model}=[taxonomy-box, draw=tree-model-b, fill=tree-pink]
\tikzstyle{section-infer}=[taxonomy-box, draw=tree-infer-b, fill=tree-blue]
\tikzstyle{section-system}=[taxonomy-box, draw=tree-sys-b, fill=tree-green]

\definecolor{tblInk}{HTML}{23313F}
\definecolor{tblRule}{HTML}{90A4B2}
\definecolor{tblStripe}{HTML}{F4F7FA}
\definecolor{tblBlue}{HTML}{326487}
\definecolor{tblBlueLight}{HTML}{DEECF9}
\definecolor{tblTeal}{HTML}{137A77}
\definecolor{tblTealLight}{HTML}{CCEDE8}
\definecolor{tblPurple}{HTML}{63499A}
\definecolor{tblGray}{HTML}{52616D}
\definecolor{tblRose}{HTML}{9E3342}
\definecolor{tblRoseLight}{HTML}{FBECEF}
\definecolor{tblTealTint}{HTML}{F3F9F8}
\definecolor{tblBlueTint}{HTML}{F4F8FC}
\definecolor{tblAmber}{HTML}{C87528}
\definecolor{tblAmberTint}{HTML}{FDF4E8}
\newcommand{\TableStyle}{\arrayrulecolor{tblRule}\setlength{\heavyrulewidth}{0.65pt}\setlength{\lightrulewidth}{0.35pt}}
\newcommand{\TblHead}[1]{\textcolor{tblInk}{\textbf{#1}}}
\newcommand{\ccnum}[2]{\tikz[baseline={(0,-2.5pt)}]{\node[shape=circle,fill=#1,draw=#1,inner sep=0.3pt,line width=0.4pt,font=\rmfamily\fontsize{6.8}{6.8}\selectfont\bfseries,text=white,minimum size=8.4pt] {#2};}}
\newcommand{\leadin}[2]{\textcolor{tblInk}{\textbf{#2}}}
\newcommand{\topichead}[2]{\par\vspace{0.8pt}\noindent\textcolor{#1!85}{\rule[-0.7pt]{1.5pt}{6.8pt}}\hspace{3.2pt}\textcolor{tblInk}{\textbf{#2:}}\ }
\newcommand{\SummaryStrip}[3]{%
  \par\vspace{1.6pt}\noindent
  \begingroup\setlength{\fboxsep}{0pt}%
  \colorbox{#2}{\textcolor{#1!85}{\vrule width 1.6pt}\hspace{4.5pt}\parbox{\dimexpr\columnwidth-10.1pt\relax}{\vspace{2.0pt}#3\vspace{2.0pt}}\hspace{4.0pt}}%
  \endgroup\par\vspace{1.4pt}%
}
\newcommand{\subbar}[2]{\par\vspace{2.0pt}\noindent\textcolor{#1!85}{\rule[-1.3pt]{2.0pt}{8.0pt}}\hspace{4pt}\textcolor{tblInk}{\textbf{#2}}\par\nobreak\vspace{0.8pt}}
\newcommand{\qtag}[3]{\tikz[baseline={(0,-1.8pt)}]{\node[rounded corners=1.5pt,fill=#2,draw=#1!32,line width=0.35pt,inner xsep=2.0pt,inner ysep=0.7pt,font=\sffamily\fontsize{6.8}{6.8}\selectfont\bfseries,text=#1!88!black] {#3};}}
\newcommand{\qone}{\qtag{tblBlue}{tblBlueLight!70}{Q1}}
\newcommand{\qtwo}{\qtag{tblBlue}{tblBlueLight!70}{Q2}}
\newcommand{\qthree}{\qtag{tblBlue}{tblBlueLight!70}{Q3}}
\newcommand{\synG}[1]{\textcolor{tblTeal!88!black}{\textbf{#1}}}
\newcommand{\repB}[1]{\textcolor{tblBlue!88!black}{\textbf{#1}}}
\newcommand{\conR}[1]{\textcolor{tblRose!90!black}{\textbf{#1}}}
\definecolor{qBoxFill}{HTML}{F4F8FC}
\definecolor{qBoxBar}{HTML}{326487}
\newcommand{\QuestionBox}[1]{%
  \par\vspace{2.8pt}\noindent
  \begin{tikzpicture}
    \node[inner xsep=7pt, inner ysep=3.8pt, fill=qBoxFill, text width=\dimexpr\columnwidth-16.5pt\relax, align=center] (qb) {#1};
    \fill[qBoxBar] (qb.north west) rectangle ([xshift=2.2pt]qb.south west);
    \draw[qBoxBar!25, line width=0.35pt] (qb.north west) -- (qb.north east) (qb.south west) -- (qb.south east);
  \end{tikzpicture}%
  \par\vspace{2.8pt}%
}
\newcommand{\cYes}{\textcolor{tblTeal}{$\checkmark$}}
\newcommand{\cYesB}{\textcolor{tblTeal}{$\boldsymbol{\checkmark}$}}
\newcommand{\cPart}{\textcolor{tblGray}{$\circ$}}
\newcommand{\cNo}{\textcolor{tblRule}{--}}

\newcommand{\PanelHead}[2]{\textcolor{#1}{\textbf{\textit{#2}}}}
\newcommand{\TableNote}[1]{\vspace{2pt}\parbox{\textwidth}{\scriptsize\textcolor{tblGray}{#1}}}
\newcommand{\pillBlue}[1]{{\setlength{\fboxsep}{1.5pt}\colorbox{tblBlueLight}{\textcolor{tblBlue!90!black}{\textbf{\scriptsize #1}}}}}
\newcommand{\pillTeal}[1]{{\setlength{\fboxsep}{1.5pt}\colorbox{tblTealLight}{\textcolor{tblTeal!90!black}{\textbf{\scriptsize #1}}}}}
\newcommand{\pillRose}[1]{{\setlength{\fboxsep}{1.5pt}\colorbox{tblRoseLight}{\textcolor{tblRose!92!black}{\textbf{\scriptsize #1}}}}}
\newcommand{\hiG}[1]{\textcolor{tblTeal!90!black}{\textbf{#1}}}
\newcommand{\hiR}[1]{\textcolor{tblRose!92!black}{\textbf{#1}}}
\newcommand{\hiB}[1]{\textcolor{tblBlue!90!black}{\textbf{#1}}}
\newcommand{\hiA}[1]{\textcolor{tblAmber!88!black}{\textbf{#1}}}

\newcommand{\resource}[2]{%
  \makebox[2.9em][l]{\textbf{#1}}\href{#2}{\scalebox{0.85}[1]{#2}}%
}

\begin{document}
\pagestyle{plain}
\title{Model Compression and Inference Acceleration for Large Language Models: A~Survey}
\author{Weizhong~Huang, Yuexiao~Ma, Xiawu~Zheng, Liujuan~Cao, and Rongrong~Ji%
\thanks{Weizhong Huang, Xiawu Zheng, Liujuan Cao, and Rongrong Ji are with the Key Laboratory of Multimedia Trusted Perception and Efficient Computing, Ministry of Education of China, Xiamen University, Xiamen 361005, China. (Corresponding author: Liujuan Cao.)}%
\thanks{Yuexiao Ma is with MMLab, College of Computing and Data Science, Nanyang Technological University, Singapore 639798.}%
\thanks{\hspace*{-\parindent}%
  \resource{Code}{https://github.com/MAC-AutoML/Awesome-LLM-Compression-and-Acceleration}\newline
  \resource{Site}{https://mac-automl.github.io/Awesome-LLM-Compression-and-Acceleration/}}}

\maketitle
\thispagestyle{plain}

\begin{abstract}
As large language models (LLMs) scale, multimodal contexts and reasoning chains grow longer. Shared weights dominate static costs, while sequential decoding and growing key--value (KV) caches drive per-request costs. To reduce these costs, model compression targets storage and computation offline, while inference acceleration targets computation and memory traffic at runtime. Most surveys focus on individual techniques or treat the paradigms separately. Even those covering both offer limited guidance on three core questions. When should practitioners choose model compression or inference acceleration? How can they preserve key capabilities? How can they combine methods to improve end-to-end efficiency? To address these questions, we present a comprehensive survey of model compression and inference acceleration for large language models. From a unified end-to-end deployment perspective, we systematically review the evolution and core techniques of both paradigms and examine their underlying connections and complementary mechanisms. First, our request latency and memory framework integrates serving systems with nine method families spanning quantization, pruning, distillation, low-rank decomposition, efficient architectures, prompt and visual-token compression, KV-cache optimization, speculative decoding, and adaptive computation. Text and multimodal evidence reveals how architecture, batch size, context length, and modality shift bottlenecks and shape each paradigm's end-to-end gains. Second, we explain why multi-step reasoning, long-range recall, and visual perception can decline sharply despite stable averages. Safeguards include sensitive-unit protection, nonuniform budget allocation at six levels, error repair, exact verification, and fine-grained testing. Third, we distill cross-family composition principles into an interaction matrix showing when combinations amplify speedups or restore accuracy and when they risk diminishing returns, compounded errors, or serving-system conflicts. Finally, we derive a four-step deployment workflow for five representative serving scenarios and outline four open research directions.
\end{abstract}

\section{Introduction}\label{sec:introduction}
\IEEEPARstart{L}{arge} language models (LLMs) have entered a new era of large-scale, long-context, multimodal, and deliberate reasoning deployment, evolving rapidly from early text-only conversational models into general-purpose engines for language understanding, code generation, and complex problem solving~\cite{comanici2025gemini25,yang2025qwen3}. This transition is propelled by three converging scaling trends. First, model parameter counts continue to expand dramatically, with frontier dense models reaching hundreds of billions of parameters and mixture-of-experts (MoE) architectures surpassing one trillion~\cite{grattafiori2024llama,deepseek2026v4pro,qwen2026qwen38model}. Second, input contexts have lengthened across both text and vision, encompassing entire codebases, retrieved corpora, multi-turn agent trajectories~\cite{comanici2025gemini25,yang2025qwen3}, and thousands of dense visual tokens projected from high-resolution images and videos in multimodal LLMs (MLLMs)~\cite{qwen2025qwen3vl,kimiteam2026kimik25}. Third, test-time scaling through extended chain-of-thought (CoT) reasoning multiplies output sequences into thousands of sequential reasoning steps prior to delivering a final answer~\cite{deepseekai2025r1,yang2025qwen3}. In this new deployment regime, serving latency, memory footprint, and compute cost have shifted from secondary engineering concerns to the primary barriers governing practical adoption and continued scaling.

\begin{figure*}[t]
\centering
\includegraphics[width=\textwidth]{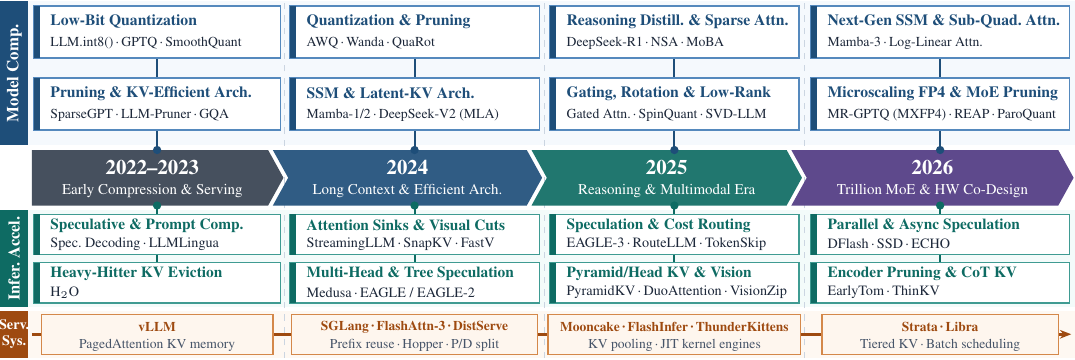}
\caption{Evolution of LLM model compression (top, blue), inference acceleration (middle, teal), and serving systems (bottom, amber) from 2022 to 2026. The central axis groups work by theme and period---early compression and serving (2022--2023), long context and efficient architectures (2024), multimodal and reasoning chains (2025), and trillion-scale MoE with hardware co-design (2026)---with milestones reviewed in Sections~\ref{sec:model_compression}--\ref{sec:inference_acceleration}.}
\label{fig:overview}
\end{figure*}

Fundamentally, these efficiency barriers stem from two distinct cost sources. The first is \emph{static model cost}: storing 16-bit weights alone requires hundreds of gigabytes to terabytes of memory---for instance, loading a 1T-parameter MoE checkpoint demands roughly 2\,TB before serving a single request, even when only a small subset of experts is active per token---and streaming weights from memory at every decoding step leaves low-concurrency generation constrained by memory bandwidth rather than peak compute~\cite{miao2025serving,lin2025qserve,chowdhury2026io}. The second is \emph{dynamic per-request cost}: each request executes autoregressive decoding sequentially while maintaining a key--value (KV) cache whose size under full attention grows with that request's sequence length~\cite{li2025kvsurvey,qin2025mooncake,xie2026strata}, further amplified by long reasoning chains~\cite{liu2026efficientreasoning,sui2025stop,ramachandran2026thinkv} and dense visual inputs~\cite{zhang2026efficientlvlm,zhang2025sparsevlm,tu2025vl}. To reduce these two cost sources, this period has witnessed the rapid rise of two complementary optimization paradigms. Targeting static model cost, \emph{model compression} shrinks shared weights or redesigns architectures before deployment through quantization~\cite{liu2025spinquant,sun2025flatquant,egiazarian2026microscaling,liang2026paroquant}, pruning~\cite{men2025shortgpt,zou2025permllm,huang2026deterministic,liu2026armor,lasby2026reap}, knowledge distillation~\cite{ko2025distillm2,shing2025taid,wang2025hawaii,zhao2026selfdistilled}, low-rank decomposition~\cite{wang2025svdllm,wang2025dobi,li2025moe,huang2026globaladmm}, and efficient architectures~\cite{yuan2025nsa,lu2025moba,lenz2025jamba,lahoti2026mamba3,zhou2026care}. Targeting dynamic per-request cost, \emph{inference acceleration} reduces runtime compute and memory traffic per request via speculative decoding~\cite{li2025eagle3,sadhukhan2025magicdec,chen2026dflash,hu2026echo,hu2026dreamr}, KV-cache optimization~\cite{qin2025cake,sharma2025minikv,staniszewski2026kvtc,ha2026kvcobra,yang2026flashcache}, prompt or visual-token compression~\cite{li2025500xcompressor,tang2026comi,yang2025visionzip,chen2026v2drop,wang2026earlytom}, and adaptive computation~\cite{bae2025mor,bajpai2025uat,yang2026deer,sun2026refrain,li2026polar}, with modern serving systems providing the runtime foundation for both paradigms, as traced chronologically in Fig.~\ref{fig:overview}.

Despite rapid advances along both fronts, model compression and inference acceleration are still predominantly studied and benchmarked in isolation. In production serving, however, neither paradigm suffices alone: the dominant latency or memory bottleneck shifts across serving workloads among weight reads, KV-cache traffic, visual encoding, and compute saturation; aggressive cost cuts under either paradigm can silently trigger abrupt losses in reasoning, long-range recall, and visual perception behind smooth averages; and uncoordinated multi-method stacks that share weights, caches, or schedules often suffer diminishing returns, compounded errors, or added runtime overhead. As a result, practitioners still face one central deployment question spanning three coupled sub-questions (\qone--\qthree):
\QuestionBox{\textcolor{tblInk}{\textbf{\emph{\mbox{When to choose model compression}\\or inference acceleration,\\how to preserve key capabilities, and\\how to combine methods\\\mbox{to improve end-to-end efficiency?}}}}}
\noindent Resolving all three together requires a unified end-to-end framework that bridges both paradigms.

\subsection{Structure of the Survey}
Following Fig.~\ref{fig:overview}, the survey progresses through four stages---\emph{foundations and taxonomy} (Section~\ref{sec:background}), \emph{paradigm-level method reviews} (Sections~\ref{sec:model_compression}--\ref{sec:inference_acceleration}), \emph{cross-paradigm evidence and mechanisms} (Sections~\ref{sec:evidence_normalization}--\ref{sec:crossfamily}), and \emph{deployment practice and outlook} (Section~\ref{sec:future_directions})---before concluding in Section~\ref{sec:conclusion}:
\begin{list}{\textcolor{tblInk}{\textbf{\arabic{enumi})}}}{\usecounter{enumi}\setlength{\leftmargin}{13pt}\setlength{\labelwidth}{10pt}\setlength{\labelsep}{3pt}\setlength{\itemsep}{1.8pt}\setlength{\topsep}{2.5pt}\setlength{\parsep}{0pt}}
\item \leadin{tblInk}{Section~\ref{sec:background} (Foundations and Taxonomy)} introduces autoregressive inference and efficiency metrics (Section~\ref{sec:prelim_metrics}), an end-to-end latency model covering visual encoding, prefill, decoding, and overhead (Section~\ref{sec:cost_model}), and our two-paradigm method taxonomy with four deployment dimensions (Section~\ref{sec:taxonomy_dims}).
\item \leadin{tblBlue}{Section~\ref{sec:model_compression} (Model Compression)} reviews five families that primarily act before deployment: quantization (Section~\ref{sec:quantization}), pruning and sparsity (Section~\ref{sec:pruning}), knowledge distillation (Section~\ref{sec:distillation}), low-rank decomposition (Section~\ref{sec:lowrank}), and efficient architectures (Section~\ref{sec:architectures}).
\item \leadin{tblTeal}{Section~\ref{sec:inference_acceleration} (Inference Acceleration and Serving Systems)} covers four runtime families: prompt and visual-token compression (Section~\ref{sec:context}), KV-cache optimization (Section~\ref{sec:kv_cache}), speculative decoding (Section~\ref{sec:speculative}), and adaptive computation (Section~\ref{sec:adaptive_computation}). Serving systems support both paradigms (Section~\ref{sec:serving}).
\item \leadin{tblInk}{Section~\ref{sec:evidence_normalization} (Empirical Comparison and Serving Boundaries)} draws on Sections~\ref{sec:model_compression}--\ref{sec:inference_acceleration} to distill patterns from published text and multimodal results (Section~\ref{sec:perf_compression}) and derive three serving boundaries across architectures, batch sizes, context lengths, and modalities (Section~\ref{sec:module_e2e}).
\item \leadin{tblInk}{Section~\ref{sec:crossfamily} (Capability Preservation and Cross-Family Composition)} examines why capabilities degrade, how averages mask losses, and how to protect sensitive units, allocate budgets at six levels, repair errors, and verify outputs (Section~\ref{sec:allocation}). It then maps interactions and derives composition principles (Section~\ref{sec:hybrid}).
\item \leadin{tblInk}{Section~\ref{sec:future_directions} (Deployment Guidelines and Future Directions)} translates Sections~\ref{sec:evidence_normalization}--\ref{sec:crossfamily} into a four-step workflow and a table for five serving regimes (Section~\ref{sec:deployment_framework}), and outlines four research directions tied to these steps (Section~\ref{sec:open_directions}).
\item \leadin{tblInk}{Section~\ref{sec:conclusion}} concludes the survey, while study-specific results, scaling notes, and matrix references appear in the \hyperref[sec:appendix]{appendix}.
\end{list}

\subsection{Contribution of the Survey}
\begin{table*}[t]
\caption{Comparison with related efficiency surveys (top: classic CNN/DNN surveys; bottom: LLM and MLLM surveys). The rightmost columns map to our two paradigms and three questions (Q1: when to choose model compression or inference acceleration; Q2: capability preservation; Q3: multi-method composition). \cYes: sustained discussion; \cPart: limited discussion; \cNo: passing mention or none.}
\label{tab:intro_survey_comparison}
\centering\scriptsize\TableStyle\setlength{\tabcolsep}{3.5pt}
\begin{tabularx}{\textwidth}{Y{0.76}Y{0.76}Y{1.48}ccccc}
\toprule\rowcolor{tblBlueLight}
\TblHead{Survey} & \TblHead{Venue} & \TblHead{Primary Focus} & \TblHead{Comp.} & \TblHead{Accel.} & \TblHead{Selection (Q1)} & \TblHead{Capability (Q2)} & \TblHead{Composition (Q3)}\\
\midrule
Han et al.~\cite{han2022dynamic} & IEEE TPAMI 2022 & Classic dynamic DNNs & \cNo & \cPart & \cNo & \cNo & \cNo \\
\rowcolor{tblStripe}
Cheng et al.~\cite{cheng2024survey} & IEEE TPAMI 2024 & Classic DNN pruning & \cPart & \cNo & \cNo & \cNo & \cNo \\
He \& Xiao~\cite{he2024structured} & IEEE TPAMI 2024 & Classic CNN structured pruning & \cPart & \cNo & \cNo & \cNo & \cNo \\
\midrule
Zhu et al.~\cite{zhu2024survey} & TACL 2024 & LLM model compression & \cYes & \cNo & \cNo & \cPart & \cNo \\
\rowcolor{tblStripe}
Wan et al.~\cite{wan2024efficient} & TMLR 2024 & Broad LLM efficiency & \cYes & \cPart & \cNo & \cNo & \cNo \\
Chavan et al.~\cite{chavan2024faster} & IJCAI 2024 & Compression \& fixed-stack eval. & \cYes & \cPart & \cPart & \cNo & \cNo \\
\rowcolor{tblStripe}
Xia et al.~\cite{xia2024speculative} & ACL Findings 2024 & Speculative decoding & \cNo & \cPart & \cNo & \cNo & \cNo \\
Zhou et al.~\cite{zhou2024efficientinference} & arXiv 2024 & Model \& system inference & \cYes & \cYes & \cPart & \cNo & \cPart \\
\rowcolor{tblStripe}
Wang et al.~\cite{wang2024modelcompression} & arXiv 2024 & Algorithms by model scale & \cYes & \cYes & \cPart & \cPart & \cPart \\
Miao et al.~\cite{miao2025serving} & ACM CSUR 2025 & LLM serving systems & \cPart & \cYes & \cPart & \cNo & \cPart \\
\rowcolor{tblStripe}
Li et al.~\cite{li2025kvsurvey} & TMLR 2025 & KV-cache management & \cNo & \cPart & \cNo & \cPart & \cPart \\
Sui et al.~\cite{sui2025stop} & TMLR 2025 & Efficient reasoning (CoT) & \cNo & \cPart & \cNo & \cPart & \cNo \\
\rowcolor{tblStripe}
Liu et al.~\cite{liu2026efficientreasoning} & IEEE TPAMI 2026 & Large reasoning models & \cPart & \cPart & \cNo & \cPart & \cNo \\
Chowdhury~\cite{chowdhury2026io} & AI Review 2026 & Inference memory \& I/O & \cPart & \cPart & \cPart & \cNo & \cPart \\
\rowcolor{tblStripe}
Zhang et al.~\cite{zhang2026efficientlvlm} & ACL Findings 2026 & Multimodal LLM inference & \cPart & \cYes & \cPart & \cPart & \cPart \\
\rowcolor{tblBlueLight!55}
\textcolor{tblBlue!84!black}{\textbf{This survey}} & \textcolor{tblRule}{--} & \textcolor{tblBlue!84!black}{\textbf{Unified model compression \& inference acceleration}} & \cYesB & \cYesB & \cYesB & \cYesB & \cYesB \\
\bottomrule
\end{tabularx}
\end{table*}
Surveys have traced different aspects of this evolution (Table~\ref{tab:intro_survey_comparison}). Early surveys focus on pruning and dynamic inference for classic CNNs and general DNNs~\cite{han2022dynamic,cheng2024survey,he2024structured}. With the rise of LLMs, some surveys have examined model compression or serving systems~\cite{zhu2024survey,wan2024efficient,miao2025serving} or benchmarked selected techniques on a fixed runtime stack~\cite{chavan2024faster,zhou2024efficientinference}, while others address speculative decoding, KV-cache management, efficient reasoning, memory I/O, and multimodal inference~\cite{xia2024speculative,li2025kvsurvey,liu2026efficientreasoning,sui2025stop,chowdhury2026io,zhang2026efficientlvlm}. Wang et al.~\cite{wang2024modelcompression} review both paradigms by algorithm family and model scale, emphasizing fine-tuning costs and generalization. Less clear is how to choose across workloads, preserve capabilities, and combine methods. We address \qone--\qthree\ from a unified end-to-end perspective. This narrative survey prioritizes representative mechanisms and published comparisons with explicit baselines and workloads.

Our survey distinguishes itself from and contributes to the existing literature in four ways:
\begin{list}{\textcolor{tblInk}{\textbf{\arabic{enumi})}}}{\usecounter{enumi}\setlength{\leftmargin}{13pt}\setlength{\labelwidth}{10pt}\setlength{\labelsep}{3pt}\setlength{\itemsep}{1.8pt}\setlength{\topsep}{2.5pt}\setlength{\parsep}{0pt}}
\item \leadin{tblBlue}{Unified taxonomy and end-to-end serving boundaries:} Our latency and memory model unifies serving systems with five compression and four acceleration families. Published comparisons reveal trade-offs across architectures, batch sizes, context lengths, and modalities (Sections~\ref{sec:background}--\ref{sec:evidence_normalization}; addressing \qone).
\item \leadin{tblTeal}{Unified diagnosis and capability-preservation framework:} We trace abrupt losses in reasoning, long-range recall, and vision that averages can mask. We organize defenses around sensitive-unit protection, six-granularity nonuniform budget allocation, error repair, exact verification, and fine-grained skill testing (Section~\ref{sec:allocation}; addressing \qtwo).
\item \leadin{tblPurple}{Cross-family composition principles and interaction map:} Our grouped map shows when combinations amplify speedups or restore accuracy and when they yield diminishing returns, compound recall errors, or disrupt serving (Section~\ref{sec:hybrid}; addressing \qthree).
\item \leadin{tblInk}{Actionable deployment workflow and progressive research roadmap:} We derive a four-step workflow for five serving regimes and outline four directions---hardware-aligned execution and benchmarks, capability-limit theory, efficiency-native co-optimization, and closed-loop adaptive serving (Section~\ref{sec:future_directions}).
\end{list}

\section{Preliminaries, Cost Analysis, and Taxonomy}
\label{sec:background}
To analyze model compression and inference acceleration under one framework and prepare for our three core questions, this section proceeds in three steps: autoregressive inference preliminaries and efficiency metrics (Section~\ref{sec:prelim_metrics}), a unified request-latency model (Section~\ref{sec:cost_model}), and our two-paradigm taxonomy with key deployment dimensions (Section~\ref{sec:taxonomy_dims}).

\subsection{Autoregressive Inference and Efficiency Metrics}
\label{sec:prelim_metrics}
\noindent\leadin{tblBlue}{Two inference phases.} Processing an LLM request consists of two stages~\cite{pope2023efficiently}. During \leadin{tblBlue}{prefill}, the model processes all input tokens in parallel (preceded by visual encoding in MLLMs) and builds the KV cache; because many tokens reuse the same weights at once, prefill is mainly compute-bound. During \leadin{tblTeal}{decoding}, the model reuses cached states to generate tokens sequentially (a loop greatly lengthened by extended reasoning chains); at small batch sizes, reading weights from GPU memory at every step makes decoding mainly memory-bandwidth-bound.

\vspace{2pt}\noindent\leadin{tblBlue}{Two memory footprints.} Two components dominate inference memory. First, \leadin{tblBlue}{static weights ($m_w$)} are shared across requests: dense models read all weights at each step, whereas MoE models separate total stored weights ($m_w^{\rm total}$) from per-token active reads ($m_w^{\rm act}\ll m_w^{\rm total}$). Second, the \leadin{tblTeal}{dynamic KV cache ($m_{\rm kv}$)} under full attention scales with $n_b n$ for a batch of $n_b$ requests of length $n$. Under long contexts or high concurrency, the KV cache $m_{\rm kv}$ can rival or exceed weight storage and become the main memory and bandwidth bottleneck.

\vspace{2pt}\noindent\leadin{tblBlue}{Three efficiency metrics.} Deployments evaluate serving speed and capacity using three metrics~\cite{pope2023efficiently,kwon2023efficient}:
\begin{list}{\textcolor{tblBlue}{$\bullet$}}{\setlength{\leftmargin}{11pt}\setlength{\labelwidth}{7pt}\setlength{\labelsep}{4pt}\setlength{\itemsep}{1.2pt plus 2pt}\setlength{\topsep}{2pt plus 3pt}\setlength{\parsep}{0pt}}
\item \leadin{tblBlue}{Time to first token (TTFT):} the wait time before the first output token appears, governed mainly by prefill (and visual encoding in MLLMs);
\item \leadin{tblBlue}{Time per output token (TPOT):} the average time to generate each subsequent token, governed mainly by per-step decode memory traffic and compute, along with tokens produced per step;
\item \leadin{tblBlue}{System throughput:} the total number of tokens generated per second across concurrent requests.
\end{list}
\noindent These metrics trade off against each other: increasing batch size $n_b$ amortizes weight reads and can raise throughput, but compute or KV capacity limits may increase TTFT and TPOT~\cite{zhong2024distserve,patel2024splitwise}.

\begin{figure*}[t]
\centering
\newcommand{\TaxSub}[1]{{\fontsize{6.6}{7.2}\selectfont\color{tblGray}#1}}
\resizebox{0.996\textwidth}{!}{%
\begin{forest}
forked edges,
for tree={
  grow=east, reversed=true, anchor=base west, parent anchor=east, child anchor=west, base=center,
  font=\rmfamily\fontsize{8.5}{9.0}\selectfont, text=tblInk, rectangle, draw=hidden-draw, align=left,
  minimum width=0pt, edge+={tblGray!85, line width=0.55pt}, s sep=0.55pt, l sep=3.4pt, fork sep=1.7pt,
  inner xsep=2.0pt, inner ysep=0.95pt, line width=0.6pt,
  ver/.style={rotate=90, child anchor=north, parent anchor=south, anchor=center},
},
leaf/.style={draw=hidden-draw, fill opacity=.55, text opacity=1, font=\rmfamily\fontsize{8.5}{9.0}\selectfont, text=tblInk, inner xsep=2.4pt, inner ysep=0.80pt, align=left, line width=0.45pt},
leaf-model/.style={leaf, draw=tree-model-b!65, fill=tree-pink},
leaf-infer/.style={leaf, draw=tree-infer-b!65, fill=tree-blue},
leaf-sys/.style={leaf, draw=tree-sys-b!75, fill=tree-green, fill opacity=.62},
where level=1{text width=1.46cm, font=\rmfamily\fontsize{7.4}{8.0}\selectfont, text=tblInk, inner xsep=2.0pt, inner ysep=1.4pt}{},
where level=2{text width=1.90cm, font=\rmfamily\fontsize{7.3}{7.9}\selectfont, text=tblInk, inner xsep=2.0pt, inner ysep=1.15pt}{},
where level=3{text width=13.70cm, font=\rmfamily\fontsize{8.5}{9.0}\selectfont, text=tblInk}{},
[LLM Model Compression and Inference Acceleration, ver, fill=tree-root, draw=tree-root, text=white, font=\rmfamily\fontsize{8.9}{9.6}\selectfont\bfseries, inner xsep=14pt, inner ysep=2.2pt
  [{\textbf{Model}\\\textbf{compression}\\\TaxSub{(weights,}\\\TaxSub{architecture)}}, section-model
    [{\textbf{Quantization}\\\TaxSub{(Sec.~\ref{sec:quantization})}}, section-model
      [{\textbf{Weight-only PTQ:} GPTQ, AWQ, GPTAQ, QuIP\#, AQLM, ParoQuant, SINQ}, leaf-model]
      [{\textbf{Activation outliers:} LLM.int8(), SmoothQuant, QuaRot, SpinQuant, FlatQuant}, leaf-model]
      [{\textbf{Formats \& co-design:} FP8, MX formats, SliM-LLM, QServe, MR-GPTQ, Quartet II}, leaf-model]
      [{\textbf{Repair \& multimodal:} EfficientQAT, ParetoQ, two-stage reasoning QAT, Q-VLM, MBQ, Quant Experts}, leaf-model]
    ]
    [{\textbf{Pruning \&}\\\textbf{sparsity}\\\TaxSub{(Sec.~\ref{sec:pruning})}}, section-model
      [{\textbf{Unstructured:} Wanda, SparseGPT, AutoPrune}, leaf-model]
      [{\textbf{Structured:} LLM-Pruner, FLAP, Sheared LLaMA, SliceGPT, ShortGPT, Lu et al., Shi et al., DDP}, leaf-model]
      [{\textbf{Semi-structured $n$:$m$:} PermLLM, SLoPe, HyperPrune, ARMOR}, leaf-model]
      [{\textbf{Activation sparsity:} TEAL, NorSA, Polar Sparsity, TwELL}, leaf-model]
    ]
    [{\textbf{Knowledge}\\\textbf{distillation}\\\TaxSub{(Sec.~\ref{sec:distillation})}}, section-model
      [{\textbf{Outputs \& rollouts:} MiniLLM, GKD, DistiLLM, SKD, TAID, DistiLLM-2, EOPD, OPSD}, leaf-model]
      [{\textbf{Reasoning \& feedback:} DeepSeek-R1, TSD-KD, RLAD}, leaf-model]
      [{\textbf{Representations \& cost:} SRA, CaRE-KD, LLaVA-MoD, HAWAII, Puzzle, GRACE}, leaf-model]
    ]
    [{\textbf{Low-rank}\\\textbf{decomposition}\\\TaxSub{(Sec.~\ref{sec:lowrank})}}, section-model
      [{\textbf{Weights \& features:} SVD-LLM, Adaptive LRC, Dobi-SVD, LEMS, SAES-SVD, AA-SVD, Global-ADMM}, leaf-model]
      [{\textbf{Residual \& low-bit:} OATS, LQER, CALDERA, LittleBit, QSVD, SRR, UniQL}, leaf-model]
      [{\textbf{Bases \& experts:} Basis Sharing, D\textsuperscript{2}-MoE, MoE-SVD}, leaf-model]
    ]
    [{\textbf{Efficient}\\\textbf{architectures}\\\TaxSub{(Sec.~\ref{sec:architectures})}}, section-model
      [{\textbf{State space \& hybrids:} Mamba, Mamba-2/3, Gated DeltaNet, Titans, Log-Linear Attn., Jamba, Bick et al.}, leaf-model]
      [{\textbf{Shared \& sparse attn.:} GQA, MLA, Gated Attn., NSA, MoBA, InfLLM-V2, CARE}, leaf-model]
      [{\textbf{MoE \& depth topology:} DeepSeekMoE, Ada-K, MC-SMoE, MoBE, REAP, MoR}, leaf-model]
      [{\textbf{Hardware co-design:} Jet-Nemotron (PostNAS), FlashAttention-3, ThunderKittens}, leaf-model]
    ]
  ]
  [{\textbf{Inference}\\\textbf{acceleration}\\\TaxSub{(per-request \&}\\\TaxSub{runtime)}}, section-infer
    [{\textbf{Prompt \& visual}\\\textbf{compression}\\\TaxSub{(Sec.~\ref{sec:context})}}, section-infer
      [{\textbf{Token filtering:} LLMLingua, LLMLingua-2, Attn-GS}, leaf-infer]
      [{\textbf{Query \& retrieval:} LongLLMLingua, LCLM, COMI, ACON}, leaf-infer]
      [{\textbf{Latent summaries:} ComprExIT, 500xCompressor}, leaf-infer]
      [{\textbf{Visual tokens:} FastV, SparseVLM, V2Drop, VisionZip, HTC-VLM, VisionSelector, EarlyTom}, leaf-infer]
    ]
    [{\textbf{KV-cache}\\\textbf{optimization}\\\TaxSub{(Sec.~\ref{sec:kv_cache})}}, section-infer
      [{\textbf{Eviction \& selection:} H\textsubscript{2}O, SnapKV, Quest, StreamingLLM, DuoAttention, RazorAttention, ThinKV}, leaf-infer]
      [{\textbf{Budget allocation:} PyramidKV, CAKE, DynamicKV, TailorKV, HeadKV, DefensiveKV, GVote}, leaf-infer]
      [{\textbf{Low-bit cache:} KIVI, KVQuant, QServe, MiniKV, AdaKVQ, KV-COBRA, KVTC}, leaf-infer]
      [{\textbf{Latent \& multimodal:} Palu, attention matching, VL-Cache, FlashCache}, leaf-infer]
    ]
    [{\textbf{Speculative}\\\textbf{decoding}\\\TaxSub{(Sec.~\ref{sec:speculative})}}, section-infer
      [{\textbf{Drafts \& parallel:} speculative sampling, Medusa, EAGLE-1/2/3, PEARL, DFlash, SSD}, leaf-infer]
      [{\textbf{Candidates \& batching:} SpecInfer, SpecDec++, LongSpec, Judge Decoding, DREAM-R, MagicDec, ECHO}, leaf-infer]
      [{\textbf{Retrieval \& online:} SuffixDecoding, SwitchSD, OnlineSPEC}, leaf-infer]
    ]
    [{\textbf{Adaptive}\\\textbf{computation}\\\TaxSub{(Sec.~\ref{sec:adaptive_computation})}}, section-infer
      [{\textbf{Exits \& shallow drafts:} CALM, UAT, DEER, LayerSkip, SPECS}, leaf-infer]
      [{\textbf{Depth \& token skipping:} System-1.5, LazyLLM, MoR, PoLar}, leaf-infer]
      [{\textbf{Routing \& budgets:} MatFormer, RouteLLM, HELIOS, REFRAIN, ASAG, TokenSkip, DECS, TRIM}, leaf-infer]
    ]
    [{\textbf{Serving}\\\textbf{systems}\\\TaxSub{(support,}\\\TaxSub{Sec.~\ref{sec:serving})}}, section-system
      [{\textbf{Memory \& kernels:} PagedAttention, FlashInfer, Jenga}, leaf-sys]
      [{\textbf{Scheduling \& split:} Sarathi-Serve, DistServe, Splitwise, Mooncake, PLA-Serve, Libra}, leaf-sys]
      [{\textbf{Prefix \& co-design:} SGLang, CacheBlend, Strata, Agentix, SparseSpec}, leaf-sys]
    ]
  ]
]
\end{forest}%
}
\caption{Taxonomy of model compression and inference acceleration for LLMs derived from Eq.~\eqref{eq:request_latency} and aligned with Fig.~\ref{fig:overview}, covering the methods reviewed in Sections~\ref{sec:model_compression}--\ref{sec:crossfamily}. Model compression typically shrinks or restructures shared weights and architecture before deployment to reduce static model cost (Section~\ref{sec:model_compression}, five families), whereas inference acceleration cuts per-request compute and memory traffic at runtime to reduce dynamic per-request cost (Section~\ref{sec:inference_acceleration}, four families). Rather than a third parallel paradigm, serving systems (amber, Section~\ref{sec:serving}) form the supporting runtime layer enabling both paradigms to deliver end-to-end speedups.}
\label{fig:paper_taxonomy}
\end{figure*}
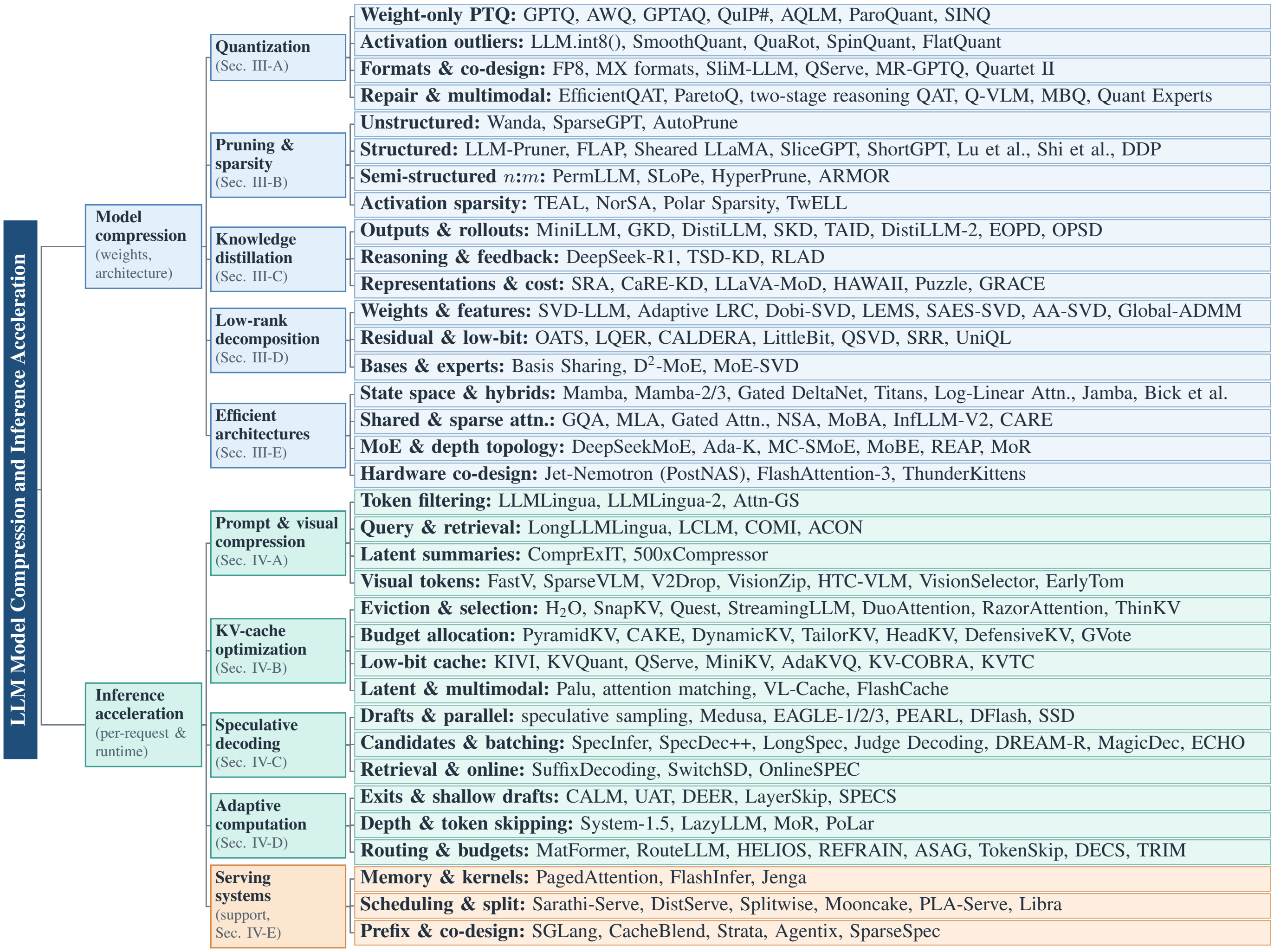

\subsection{Unified Request-Latency Formulation}
\label{sec:cost_model}
To analyze model compression, inference acceleration, and their combinations on one quantitative scale, we summarize the two inference phases and two memory footprints from Section~\ref{sec:prelim_metrics} in a single-request end-to-end latency equation:
{\small\medmuskip=1.5mu\thickmuskip=2mu
\begin{equation}
t_{\rm req} \approx \underbrace{t_{\rm vis}(n_{\rm vis}) + t_{\rm pre}(n_{\rm in})}_{\text{Vision + prefill}} + \underbrace{\frac{n_{\rm out}-1}{\tau}t_{\rm dec}(m_w,m_{\rm kv},n_b)}_{\text{Subsequent decoding}} + t_o.
\label{eq:request_latency}
\end{equation}}
\noindent Eq.~\eqref{eq:request_latency} sums three components:
\begin{list}{\textcolor{tblBlue}{$\bullet$}}{\setlength{\leftmargin}{11pt}\setlength{\labelwidth}{7pt}\setlength{\labelsep}{4pt}\setlength{\itemsep}{1.2pt}\setlength{\topsep}{2pt}\setlength{\parsep}{0pt}}
\item \leadin{tblBlue}{Visual encoding and prefill time ($t_{\rm vis}(n_{\rm vis}) + t_{\rm pre}(n_{\rm in})$):} $n_{\rm vis}$ measures the encoder's visual input in tokens (zero for text), and $n_{\rm in}$ counts text and visual tokens entering the LLM.
\item \leadin{tblBlue}{Decode time ($((n_{\rm out}-1)/\tau)\,t_{\rm dec}$)} covers the remaining $n_{\rm out}-1$ of $n_{\rm out}$ output tokens. At current context length $n$, each target pass yields $\tau$ tokens on average ($\tau=1$ for standard decoding). Each pass incurs decode time $t_{\rm dec}$ governed by static weights $m_w$ (MoE reads depend on the union of active experts), dynamic KV cache $m_{\rm kv}$, and batch size $n_b$.
\item \leadin{tblBlue}{Auxiliary overhead ($t_o$):} runtime, kernel, and scheduling costs not counted above.
\end{list}
\noindent For $n_{\rm out}>1$, $t_{\rm req}=\mathrm{TTFT}+(n_{\rm out}-1)\mathrm{TPOT}$, counting $t_o$ once (Section~\ref{sec:prelim_metrics}). A synchronous equal-length batch yields $n_b n_{\rm out}/t_{\rm req}$ output tokens/s with the necessary memory condition $m_w^{\rm total} + m_{\rm kv} \le m_{\max}$.

Eq.~\eqref{eq:request_latency} directly anchors our three core questions within one framework:

{\clubpenalty=10000
\vspace{1.5pt}\noindent\ccnum{tblBlue}{1}~\leadin{tblBlue}{When to choose model compression or inference acceleration} (\qone)\leadin{tblBlue}{:} Because total latency sums all stages, speeding up one term alone is bounded by untouched terms and auxiliary overhead $t_o$: compressing static weights $m_w$ alone yields limited speedup when long contexts, KV caches $m_{\rm kv}$, or visual encoding $t_{\rm vis}$ dominate, whereas larger batches can make short-context decoding compute-bound, and MoE models separate total stored weights ($m_w^{\rm total}$) from active reads ($m_w^{\rm act}$). Architecture, batch size, context length, and modality thus jointly govern when to choose model compression or inference acceleration.

\vspace{1.5pt}\noindent\ccnum{tblBlue}{2}~\leadin{tblBlue}{How to preserve key capabilities} (\qtwo)\leadin{tblBlue}{:} Reducing any term in Eq.~\eqref{eq:request_latency}, whether shrinking weights $m_w$ and model capacity or trimming input tokens ($n_{\rm in}, n_{\rm vis}$), KV caches $m_{\rm kv}$, or decoding steps, can harm sensitive weights, drop key context, or introduce verification errors, degrading reasoning, recall, and visual ability in ways average metrics often miss; preserving these capabilities requires sensitive-unit protection, error repair, exact verification, and nonuniform budget allocation.

\vspace{1.5pt}\noindent\ccnum{tblBlue}{3}~\leadin{tblBlue}{How to combine methods to improve end-to-end efficiency} (\qthree)\leadin{tblBlue}{:} Because methods share weights, KV states, and execution schedules, combining methods across \emph{different} terms of Eq.~\eqref{eq:request_latency} (such as compressing static weights $m_w$ alongside shrinking dynamic KV cache $m_{\rm kv}$) can compound speedup or repair accuracy, whereas stacking methods on the \emph{same} term can lead to diminishing returns, error accumulation, or extra overhead $t_o$.\par}

\begin{table*}[t]
\caption{Overview of the nine model compression (top) and inference acceleration (bottom) families, mapping each family to Eq.~\eqref{eq:request_latency} and our three core questions (Q1--Q3).}
\label{tab:multidimensional_taxonomy}
\centering\scriptsize\TableStyle\setlength{\tabcolsep}{2.5pt}
\begin{tabularx}{\textwidth}{Y{0.54}Y{0.76}Y{1.22}Y{1.24}Y{1.24}}
\toprule\rowcolor{tblBlueLight}
\TblHead{Method Family} & \TblHead{When It Acts (Q1)} & \TblHead{Eq.~\eqref{eq:request_latency} Target (Q1)} & \TblHead{Main Capability Risk (Q2)} & \TblHead{Runtime Need \& Composition (Q3)}\\
\midrule
\textcolor{tblBlue}{\textbf{Quantization}} & Before deploy & Weights $m_w$, prefill $t_{\rm pre}$, decode $t_{\rm dec}$ & Harms sensitive weights (reason/vision) & Low-bit kernels; pairs with KV cuts\\
\rowcolor{tblStripe}
\textcolor{tblBlue}{\textbf{Pruning/sparsity}} & Offline or runtime & Weights or per-step compute & Drops sensitive weights (reason/recall) & Sparse or structured kernel support\\
\textcolor{tblBlue}{\textbf{Distillation}} & Before deploy (train) & Weights $m_w$, overall compute & Smaller capacity hurts reasoning/vision & No teacher at inference\\
\rowcolor{tblStripe}
\textcolor{tblBlue}{\textbf{Low-rank}} & Before deploy & Weights $m_w$, memory traffic & Truncation loses sensitive weight info & Efficient kernels; repairs quant.\ error\\
\textcolor{tblBlue}{\textbf{Efficient arch.}} & Before deploy (design) & Weights $m_w$, KV $m_{\rm kv}$, prefill $t_{\rm pre}$ & Replacing attention hurts recall/reasoning & Custom runtime; stacks with quant./KV\\
\midrule
\rowcolor{tblStripe}
\textcolor{tblTeal}{\textbf{Prompt/visual}} & Runtime & Prefill or downstream work; early cuts may lower $t_{\rm vis}$ & Drops key context or visual info & Watch overhead $t_o$; pairs with decode\\
\textcolor{tblTeal}{\textbf{KV cache}} & Runtime (prefill/decode) & KV storage $m_{\rm kv}$ or reads & Drops key context (recall, reasoning) & Cache kernels; avoid same-term stack\\
\rowcolor{tblStripe}
\textcolor{tblTeal}{\textbf{Speculative}} & Runtime (decode) & Raises tokens/step $\tau$, lowers TPOT & Lossy verify adds verify/reasoning loss & Verifier/scheduler; fades at large batch $n_b$\\
\textcolor{tblTeal}{\textbf{Adaptive}} & Routing, prefill or decode & Cuts steps $n_{\rm out}$ or decode $t_{\rm dec}$ & Early exit or skipping hurts reasoning & Dynamic batching to curb overhead $t_o$\\
\bottomrule
\end{tabularx}
\end{table*}

\subsection{Taxonomy and Characterization Dimensions}
\label{sec:taxonomy_dims}
Grounded in Eq.~\eqref{eq:request_latency}, the divide between static weights ($m_w$, reflecting static model cost) and dynamic terms ($n_{\rm in},n_{\rm vis},m_{\rm kv},n_{\rm out},\tau$, including batch KV storage) partitions existing methods into two core paradigms, supported by serving systems underneath (Fig.~\ref{fig:paper_taxonomy}):

\begin{list}{\textcolor{tblBlue}{\rule[0.8pt]{4.0pt}{4.0pt}}}{\setlength{\leftmargin}{11pt}\setlength{\labelwidth}{7pt}\setlength{\labelsep}{4pt}\setlength{\itemsep}{1.2pt}\setlength{\topsep}{2pt}\setlength{\parsep}{0pt}}
\item \leadin{tblBlue}{Model compression} (Section~\ref{sec:model_compression}) primarily targets weights or architecture before deployment across five families (quantization, pruning, knowledge distillation, low-rank decomposition, and efficient architectures), trading one-time preparation or training cost $p_m$ for lasting reductions in static weights $m_w$ (total $m_w^{\rm total}$ and active $m_w^{\rm act}$) or per-step compute, with efficient architectures also curbing dynamic KV cache $m_{\rm kv}$ or long-context prefill $t_{\rm pre}$.
\item[\textcolor{tblTeal}{\rule[0.8pt]{4.0pt}{4.0pt}}] \leadin{tblTeal}{Inference acceleration} (Section~\ref{sec:inference_acceleration}) cuts per-request runtime compute and memory traffic across four families: prompt and visual-token compression can reduce downstream work and, for early visual cuts, $t_{\rm vis}$; KV-cache optimization reduces storage $m_{\rm kv}$ or reads; speculative decoding raises tokens per step $\tau$; and adaptive computation lowers output tokens $n_{\rm out}$ or skips redundant layers.
\item[\textcolor{tblAmber}{\rule[0.8pt]{4.0pt}{4.0pt}}] \leadin{tblInk}{Serving systems} (Section~\ref{sec:serving}), rather than a third parallel paradigm, form the supporting runtime layer underneath both paradigms, turning algorithmic savings into end-to-end speedups through memory management, batch scheduling, prefix reuse, and efficient kernels that sustain larger batch sizes $n_b$, shorten prefill $t_{\rm pre}$, and curb auxiliary overhead $t_o$.
\end{list}

\noindent Table~\ref{tab:multidimensional_taxonomy} maps all nine families directly to Eq.~\eqref{eq:request_latency} and Q1--Q3, providing a side-by-side overview of \leadin{tblBlue}{when each family acts and which Eq.~\eqref{eq:request_latency} term it targets} (\qone), its \leadin{tblTeal}{main capability risk} (\qtwo), and its \leadin{tblPurple}{runtime needs and composition behavior} (\qthree). Comparing the top and bottom halves of Table~\ref{tab:multidimensional_taxonomy} shows why neither paradigm suffices alone: weight-only quantization reduces static weight storage $m_w$ but leaves KV bytes per token unchanged when the architecture and cache precision are fixed; conversely, inference acceleration cuts per-request runtime compute and memory traffic without necessarily changing target weights, subject to compute limits and overhead $t_o$. Addressing all bottlenecks in Eq.~\eqref{eq:request_latency} therefore requires coordinating both paradigms. Next, Sections~\ref{sec:model_compression} and~\ref{sec:inference_acceleration} review specific model compression and inference acceleration methods following this taxonomy.

\section{Model Compression}
\label{sec:model_compression}

\begin{figure*}[t]
\centering
\includegraphics[width=\textwidth]{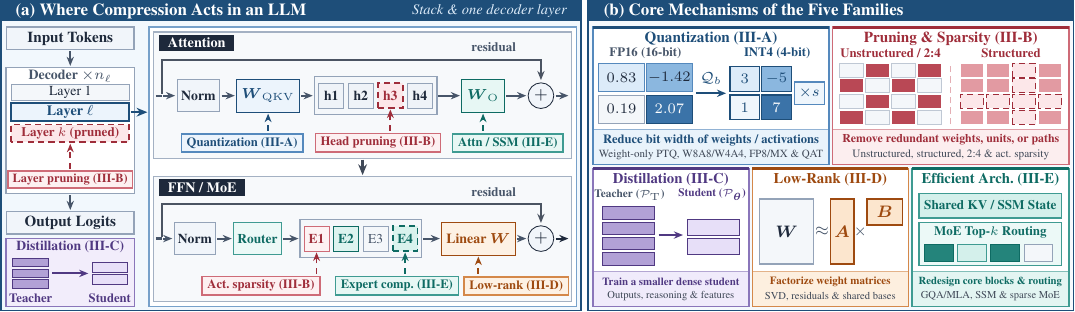}
\caption{Where and how the five model compression families (Sections~\ref{sec:quantization}--\ref{sec:architectures}) act. (a) Compression targets across the LLM stack (layer pruning, distillation) and one decoder layer (quantization, head pruning, activation sparsity, low-rank decomposition, attention/SSM redesign, and MoE expert compression); (b) core mechanisms of all five families.}
\label{fig:arch_model}
\end{figure*}

We first review model compression, which typically shrinks or restructures shared weights and architecture before deployment to reduce static model cost, trading one-time preparation or training cost $p_m$ for lasting reductions in static weights $m_w$ or per-step compute (Fig.~\ref{fig:arch_model}). Following Section~\ref{sec:taxonomy_dims}, five families span this paradigm: quantization reduces numerical precision, pruning removes redundant weights or structural units, knowledge distillation trains compact students, low-rank decomposition factorizes weight matrices, and efficient architectures redesign core blocks.

\subsection{Quantization}
\label{sec:quantization}
Quantization represents model weights (and optionally activations) at reduced bit width while preserving network topology. Using 4 bits per weight instead of 16 cuts raw storage by 75\% and can reduce memory-bound decode time $t_{\rm dec}$ (Eq.~\eqref{eq:request_latency}). Quantizing both weights and activations can also enable low-precision tensor cores, accelerating compute-bound prefill $t_{\rm pre}$ and large-batch decoding. A $b$-bit uniform affine quantizer maps $\boldsymbol{T}$ to discrete levels via scale $s$, zero point $z$, and $[q_{\min},q_{\max}]$:
\begin{equation}
\mathcal{Q}_b(\boldsymbol{T})=s\left[\operatorname{clip}(\lfloor\boldsymbol{T}/s\rceil+z,q_{\min},q_{\max})-z\right].
\label{eq:quant}
\end{equation}
Setting $z=0$ yields symmetric quantization with simpler kernels. Sharing $(s,z)$ per tensor, per channel, or per group trades metadata overhead against reconstruction accuracy (KV precision is covered in Section~\ref{sec:kv_cache}).

\topichead{tblBlue}{Weight-only post-training quantization}
Weight-only PTQ (e.g., W4A16) quantizes parameters without retraining and dequantizes on the fly during matrix--vector execution, serving as the standard baseline for small-batch decoding. Naive round-to-nearest (RTN) degrades accuracy because a few input channels exhibit disproportionately large activations. With calibration activations $\boldsymbol{X}$, many methods minimize $\|\boldsymbol{W}\boldsymbol{X}-\widetilde{\boldsymbol{W}}\boldsymbol{X}\|_{\rm F}^2$. At 4 bits, GPTQ applies approximate second-order Hessian compensation across columns~\cite{frantar2023optq}, AWQ protects salient channels via activation-aware scaling~\cite{lin2024awq}, and GPTAQ asymmetrically corrects accumulated cross-layer quantization drift~\cite{li2025gptaq}. Below 4 bits, scalar grids degrade sharply, motivating incoherence transforms with lattice codebooks (QuIP\#~\cite{tseng2024quip}) and additive vector quantization (AQLM~\cite{egiazarian2024extreme}). Recent schemes cut transform and calibration cost via fused Givens rotations (ParoQuant~\cite{liang2026paroquant}) or calibration-free Sinkhorn normalization (SINQ~\cite{muller2026sinq}).

\topichead{tblBlue}{Weight--activation quantization and outlier mitigation}
Joint weight--activation quantization (W8A8 or W4A4) enables low-bit tensor cores for prefill $t_{\rm pre}$ and large batches. The central obstacle is persistent activation outliers: a few channels reach extreme magnitudes and inflate rounding noise across normal channels. Beyond mixed-precision channel decomposition (LLM.int8()~\cite{dettmers2022gpt3}), equivalence transforms apply $\boldsymbol{W}'=\boldsymbol{W}\boldsymbol{G}$ and $\boldsymbol{X}'=\boldsymbol{G}^{-1}\boldsymbol{X}$, preserving $\boldsymbol{W}\boldsymbol{X}$ exactly while suppressing activation spikes. Methods advance from diagonal scaling (SmoothQuant~\cite{xiao2023smoothquant}) and fixed Hadamard rotations (QuaRot~\cite{ashkboos2024quarot}) to learned orthogonal rotations (SpinQuant~\cite{liu2025spinquant}) and lightweight affine maps (FlatQuant~\cite{sun2025flatquant}).

\topichead{tblBlue}{Formats and system co-design}
Reduced bit widths deliver wall-clock speedups only when paired with native GPU kernels or memory-bound execution. Microscaling (MX) uses a shared power-of-two scale per block of FP8, FP6, FP4, or INT8 elements~\cite{rouhani2023microscaling}, although finer blocks add scale metadata to effective bits per weight. System co-designs include sensitivity-based mixed precision (SliM-LLM~\cite{huang2025slimllm}), W4A8KV4 fused serving kernels (QServe~\cite{lin2025qserve}), and unbiased native NVFP4 pre-training (Quartet II~\cite{panferov2026quartet2}). MR-GPTQ~\cite{egiazarian2026microscaling} further shows that narrow MX blocks alter standard FP4 outlier behavior, requiring block-aligned Hadamard rotations and MSE-fitted scales.

\topichead{tblBlue}{Training-based repair and multimodal quantization}
When aggressive PTQ incurs excessive quality loss, lightweight quantization-aware training (QAT) restores accuracy at moderate preparation cost $p_m$. EfficientQAT optimizes blockwise weights followed by end-to-end step sizes~\cite{chen2025efficientqat}. ParetoQ characterizes 1--4 bit QAT scaling laws and reveals a sharp quality transition below 2 bits~\cite{liu2025paretoq}. Two-stage reasoning QAT combines mixed-domain calibration with reward rectification to stabilize long chain-of-thought models~\cite{okoshi2026ultralowbit}. In MLLMs, abundant text tokens skew calibration statistics away from sparse visual features. To address this imbalance, Q-VLM groups layers by cross-layer entropy~\cite{wang2024q}, MBQ weights reconstruction loss by modality sensitivity~\cite{li2025mbq}, and Quant Experts applies token-adaptive low-rank expert repair~\cite{jia2026quantexperts}.

\SummaryStrip{tblBlue}{tblBlueTint}{\leadin{tblBlue}{Summary and trade-offs:} Quantization shrinks static weights $m_w$ cleanly: 4-bit weight-only PTQ excels in memory-bandwidth-bound decoding, while W8A8, FP8, and NVFP4 target compute-bound prefill and large batches (\qone). Sub-4-bit reasoning and visual ability require rotation, modality-aware calibration, or QAT (\qtwo); 4-bit weights pair strongly with sparse or low-bit KV caches, while pairing with speculative decoding requires keeping auxiliary overhead $t_o$ low (\qthree).}

\subsection{Pruning and Sparsity}
\label{sec:pruning}
Pruning removes redundant weights, structural units, or input-dependent paths. Static pruning can reduce storage and work if the layout and kernels exploit sparsity, whereas dynamic activation sparsity skips per-token compute without shrinking $m_w$. Scattered zeros can preserve quality but are hard to exploit on GPUs. Removing channels, heads, or layers may cost more accuracy. Layerwise static pruning selects a mask $\boldsymbol{S}\in\mathcal{S}$ and optional updated weights $\widetilde{\boldsymbol{W}}$ to minimize calibration error:
\begin{equation}
\min_{\boldsymbol{S}\in\mathcal{S},\,\widetilde{\boldsymbol{W}}}\ \|\boldsymbol{W}\boldsymbol{X}-(\boldsymbol{S}\odot\widetilde{\boldsymbol{W}})\boldsymbol{X}\|_{\rm F}^2.
\label{eq:pruning}
\end{equation}
Methods differ in mask shape $\mathcal{S}$, error repair, and GPU speed~\cite{cheng2024survey,he2024structured}.

\topichead{tblBlue}{Unstructured pruning}
Unstructured pruning zeroes individual weights anywhere in a matrix, often preserving accuracy well at a given sparsity. Wanda scores weights by $\omega_{ij}=|w_{ij}|\|\boldsymbol{X}_{j,:}\|_2$ without updates~\cite{sun2024simple}, SparseGPT adds fast second-order repair~\cite{frantar2023sparsegpt}, and AutoPrune automates scoring and nonuniform layer ratios~\cite{kang2026autoprune}. Yet irregular zero patterns add index overhead and rarely accelerate standard GPUs without custom sparse kernels.

\topichead{tblBlue}{Structured pruning}
Structured pruning removes whole heads, feed-forward network (FFN) channels, hidden dimensions, or layers, yielding smaller dense models that can run faster when engines support the reduced shapes. Early work prunes coupled groups with LoRA recovery (LLM-Pruner~\cite{ma2023llm}) or rotated hidden dimensions (SliceGPT~\cite{ashkboos2024slicegpt}). Newer work targets whole layers and end-to-end masks: ShortGPT drops low-impact blocks~\cite{men2025shortgpt}, Lu et al.~\cite{lu2026reassessing} and Shi et al.~\cite{shi2026collapse} explain sudden decision-accuracy collapse despite smooth perplexity, and DDP learns deterministic $\ell_0$ masks with real vLLM speedups~\cite{huang2026deterministic}.

\topichead{tblBlue}{Semi-structured pruning}
$n$:$m$ pruning (typically 2:4) can exploit compatible sparse tensor cores. Recent methods align salient weights with hardware slots via channel permutations (PermLLM~\cite{zou2025permllm}) or hypernetworks (HyperPrune~\cite{sun2026hyperprune}); SLoPe pairs bidirectional sparsity with low-rank kernels~\cite{mozaffari2025slope}, and ARMOR adds compact block-diagonal repair~\cite{liu2026armor}.

\topichead{tblBlue}{Activation sparsity}
Activation sparsity skips inactive neurons or heads at runtime without deleting weights. Training-free magnitude gating (TEAL~\cite{liu2025training}) and covariance gating (NorSA~\cite{gu2026norsa}) excel at small batches, but larger batches union active MLP neurons across requests and turn dense again. Polar Sparsity instead targets sparse attention heads~\cite{shrestha2025polar}, while TwELL outputs hardware-ready tile layouts directly from the gate~\cite{cetin2026sparser}.

\SummaryStrip{tblBlue}{tblBlueTint}{\leadin{tblBlue}{Summary and trade-offs:} Structured pruning can reduce static weights $m_w$ and FLOPs for large-batch ($n_b$) serving, 2:4 uses sparse tensor cores, unstructured pruning rarely speeds up dense GPUs, and activation sparsity fades at large $n_b$ (\qone). Preventing abrupt layer-pruning collapse behind smooth perplexity requires nonuniform allocation and repair (\qtwo); pruning pairs cleanly with compact low-rank factors or quantization (\qthree).}

\subsection{Knowledge Distillation}
\label{sec:distillation}
Knowledge distillation trains a compact student to imitate a teacher's outputs or hidden features, even across architectures or tokenizers. A smaller dense student can reduce $m_w$, $t_{\rm pre}$, and $t_{\rm dec}$ on standard kernels at training cost $p_m$. Given an aligned prefix $\boldsymbol{c}_t$, teacher $\mathcal{P}_{\rm T}$, student $\mathcal{P}_{\boldsymbol{\theta}}$, divergence $\mathcal{D}$, and rollout distribution $\mathcal{P}_{\rm roll}$, token-level distillation on aligned output spaces minimizes
\begin{equation}
\mathcal{L}_{\rm KD}(\boldsymbol{\theta})=\mathbb{E}_{\boldsymbol{y}\sim \mathcal{P}_{\rm roll}}\!\left[\sum_{t} \mathcal{D}\!\left(\mathcal{P}_{\rm T}(\cdot\mid \boldsymbol{c}_t)\,\|\,\mathcal{P}_{\boldsymbol{\theta}}(\cdot\mid \boldsymbol{c}_t)\right)\right].
\label{eq:distillation}
\end{equation}

\topichead{tblBlue}{Outputs and rollout policies}
Training a student solely on fixed teacher text creates a mismatch at test time, when the student must continue from its own generated words. Standard forward KL can also blur sharp predictions across multiple valid answers. MiniLLM addresses both by pairing reverse KL with student-generated rollouts~\cite{gu2024minillm}. GKD extends this on-policy setup to general divergences~\cite{agarwal2024policy}, and DistiLLM adds skew KL with adaptive replay~\cite{ko2024distillm}. Later work stabilizes training via interleaved teacher--student sampling (SKD~\cite{xu2025speculative}), smooth or contrastive targets (TAID~\cite{shing2025taid}, DistiLLM-2~\cite{ko2025distillm2}), entropy-guided KL mixing (EOPD~\cite{jin2026eopd}), and teacher-free self-distillation from reference solutions (OPSD~\cite{zhao2026selfdistilled}).

\topichead{tblBlue}{Reasoning and feedback}
In DeepSeek-R1's experiments, teaching compact dense models from an RL teacher's long reasoning traces outperformed direct RL on the smaller models~\cite{deepseekai2025r1}. Matching every token rigidly with uniform KL can suppress valid alternative paths. TSD-KD focuses supervision on high-entropy steps~\cite{kim2026tsdkd}, while RLAD replaces fixed KL with a trust-region likelihood objective~\cite{zhang2026rlad}.

\topichead{tblBlue}{Representation alignment and component-level transfer}
Feature-level distillation goes beyond output probabilities. SRA aligns spans across mismatched tokenizers~\cite{dao2026sra}, and CaRE-KD uses confidence gates to curb hallucinations~\cite{sengupta2026carekd}. Component transfer also builds sparse-MoE multimodal students (LLaVA-MoD~\cite{shu2025llava}), merges vision experts (HAWAII~\cite{wang2025hawaii}), prepares modular blocks for hardware NAS (Puzzle~\cite{bercovich2025puzzle}), and screens teacher--student pairs via gradients (GRACE~\cite{panigrahi2026grace}).

\SummaryStrip{tblBlue}{tblBlueTint}{\leadin{tblBlue}{Summary and trade-offs:} Distillation can yield compact students that reduce weights $m_w$, prefill $t_{\rm pre}$, and decode $t_{\rm dec}$ on standard kernels at higher offline cost $p_m$ (\qone). On-policy rollouts and entropy-focused objectives better preserve reasoning (\qtwo), and students can pair with quantization, KV cuts, and speculative decoding (\qthree).}

\subsection{Low-Rank Decomposition}
\label{sec:lowrank}
Large linear weight matrices often contain correlated rows or columns that can be approximated more compactly. Low-rank decomposition replaces a $d_1\times d_2$ weight or residual matrix with factors $\boldsymbol{A}\in\mathbb{R}^{d_1\times r}$ and $\boldsymbol{B}\in\mathbb{R}^{r\times d_2}$ fitted on calibration activations $\boldsymbol{X}$:
\begin{equation}
\widehat{\boldsymbol{W}}=\boldsymbol{A}\boldsymbol{B},\qquad \min_{\boldsymbol{A},\boldsymbol{B}}\ \|\boldsymbol{W}\boldsymbol{X}-\boldsymbol{A}\boldsymbol{B}\boldsymbol{X}\|_{\rm F}^2.
\label{eq:lowrank}
\end{equation}
At equal precision, replacing $\boldsymbol{W}$ by the factors saves storage if $r(d_1+d_2)<d_1 d_2$. For a residual correction, the footprint also includes the retained base weights. Splitting one matrix multiply into two can also add GPU launch overhead unless fused kernels are used.

\topichead{tblBlue}{Weight and feature factorization}
Plain SVD on raw weights ignores how inputs scale each direction and hurts perplexity badly. SVD-LLM whitens activations before truncation and updates factors sequentially so smaller singular values match smaller output errors~\cite{wang2025svdllm}. Because layers differ in sensitivity, Adaptive LRC~\cite{ji2024adaptive}, Dobi-SVD~\cite{wang2025dobi}, and KFAC-SVD integer programming (LEMS~\cite{thoma2026lems}) assign nonuniform ranks across layers. To prevent drift from piling up across layers and cut unfused overhead, SAES-SVD corrects upstream error in closed form~\cite{hu2026saessvd}, AA-SVD blends original and shifted activations~\cite{sinha2026aasvd}, and global ADMM pairs cross-layer factorization with fused GPU kernels~\cite{huang2026globaladmm}.

\topichead{tblBlue}{Hybrid residual repair and low-bit factors}
Because LLM weight spectra decay slowly, standalone low-rank cuts lose detail quickly. Instead, many designs add a small low-rank branch to fix errors left by pruning or quantization. OATS alternates sparse and low-rank steps for real CPU speedups~\cite{zhang2025oats}. Likewise, LQER~\cite{zhang2024lqer}, CALDERA~\cite{saha2024compressing}, LittleBit~\cite{lee2025littlebit}, QSVD (for MLLMs)~\cite{wang2025qsvd}, SRR~\cite{cho2026preserve}, and UniQL (for edge Transformers and SSMs)~\cite{chiang2026uniql} combine low-bit backbones with compact low-rank repair branches.

\topichead{tblBlue}{Shared bases and experts}
Instead of compressing every layer separately, Basis Sharing reuses low-rank bases across similar deep blocks~\cite{wang2025basis}. For MoE models, D$^2$-MoE stores a shared base plus low-rank expert deltas~\cite{gu2025delta}, and MoE-SVD shares right factors across experts~\cite{li2025moe}.

\SummaryStrip{tblBlue}{tblBlueTint}{\leadin{tblBlue}{Summary and trade-offs:} Low-rank truncation can harm quality more than 4-bit PTQ. Fusion can improve speed (\qone), while whitening and nonuniform ranks limit error drift (\qtwo). Low-rank correction supports shared-basis MoE cuts and error repair atop quantization or pruning (\qthree).}

\subsection{Efficient Architectures}
\label{sec:architectures}
Efficient architectures redesign core layers, attention, or routing to attack Eq.~\eqref{eq:request_latency} directly. They curb quadratic prefill $t_{\rm pre}$, linear KV growth $m_{\rm kv}$, or dense per-token FLOPs, trading higher pretraining or conversion cost $p_m$ for a much higher structural ceiling.

\topichead{tblBlue}{State-space, neural-memory, and hybrid models}
Unlike Transformers storing full per-token KV history, state-space models (SSMs) use a fixed-size recurrent state:
\begin{equation}
\boldsymbol{s}_t=\boldsymbol{A}(\boldsymbol{x}_t)\boldsymbol{s}_{t-1}+\boldsymbol{B}(\boldsymbol{x}_t)\boldsymbol{x}_t,\quad \boldsymbol{y}_t=\boldsymbol{C}(\boldsymbol{x}_t)\boldsymbol{s}_t.
\label{eq:ssm}
\end{equation}
The recurrent state in each such layer has fixed size. In a hybrid model, any full-attention layers still accumulate KV states as the context grows. Mamba introduces input-selective state transitions~\cite{gu2024mamba}, and Mamba-2 connects recurrence to structured attention duality~\cite{dao2024transformers}. Gated DeltaNet~\cite{yang2025gateddelta}, Titans~\cite{behrouz2025titans}, and Log-Linear Attention~\cite{guo2026loglinear} expand associative memory capacity and interpolate smoothly toward full attention. To improve recall, hybrids interleave SSM and attention layers (Jamba~\cite{lenz2025jamba}) or retain retrieval heads in distilled SSMs~\cite{bick2026retrieval}. Mamba-3 improves SSM decoding efficiency~\cite{lahoti2026mamba3}.

\topichead{tblBlue}{Shared, gated, and sparse attention}
Inside Transformers, grouped-query attention (GQA) shares key/value heads across queries~\cite{ainslie2023gqa}, multi-head latent attention (MLA) compresses keys and values into a small shared latent vector~\cite{deepseekai2024v2}, and Gated Attention adds output gating to remove attention sinks~\cite{qiu2025gated}. Trainable sparse attention reduces long-context compute via hardware-aligned blocks (NSA~\cite{yuan2025nsa}), block routing (MoBA~\cite{lu2025moba}), and parameter-free dense/sparse switching (InfLLM-V2~\cite{zhao2026infllmv2}). Post-hoc CARE converts pretrained GQA into MLA via whitened SVD~\cite{zhou2026care}, while FlashAttention-3 speeds up exact attention through IO-aware tiling~\cite{shah2024flashattention}.

\topichead{tblBlue}{MoE, expert compression, and depth topology}
The router $\mathcal{G}$ selects the top-$k$ experts $\mathcal{E}_e$ per token, separating total stored weights ($m_w^{\rm total}$) from per-token active reads ($m_w^{\rm act}$) and compute:
\begin{equation}
\boldsymbol{y}=\sum_{e\in\operatorname{Top}_k(\mathcal{G}(\boldsymbol{x}))}\mathcal{G}_e(\boldsymbol{x})\,\mathcal{E}_e(\boldsymbol{x}).
\label{eq:moe}
\end{equation}
DeepSeekMoE adds fine-grained and shared experts~\cite{dai2024deepseekmoe}, and Ada-K varies expert count per token~\cite{yue2024ada}. Without offloading, the serving GPUs hold all experts. To reduce $m_w^{\rm total}$, MoBE shares bases across experts~\cite{chen2026mobe} and REAP prunes cold experts in one shot~\cite{lasby2026reap}. Mixture-of-Recursions further shares weights across dynamically routed layer depths~\cite{bae2025mor}.

\topichead{tblBlue}{Hardware-native co-design}
Hardware-aware design searches directly for fast layouts: Jet-Nemotron's PostNAS optimizes attention placement atop pretrained weights~\cite{gu2025jetnemotron}, while ThunderKittens offers tile-level GPU primitives for writing fast custom kernels~\cite{spector2025thunderkittens}.

\begin{figure*}[t]
\centering
\includegraphics[width=\textwidth]{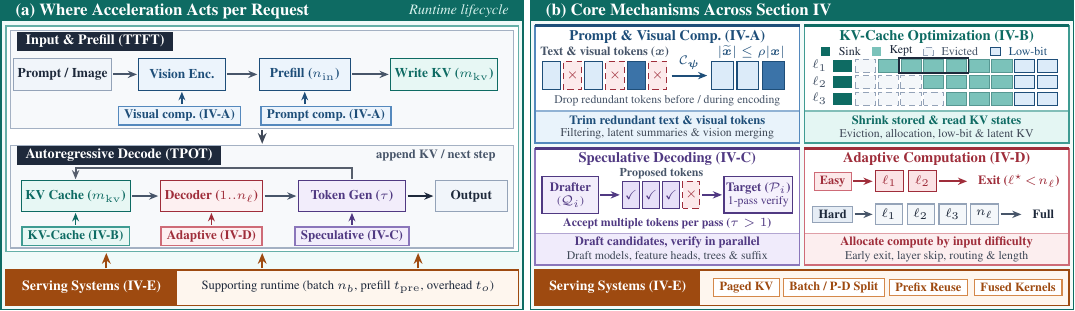}
\caption{Where and how inference acceleration (Sections~\ref{sec:context}--\ref{sec:adaptive_computation}) and its supporting serving systems layer (Section~\ref{sec:serving}) act per request along Eq.~\eqref{eq:request_latency}. (a) Action points across input/prefill (TTFT), KV cache, autoregressive decode (TPOT), and the runtime serving foundation; (b) core mechanisms of all four acceleration families and the serving layer.}
\label{fig:arch_infer}
\end{figure*}

\SummaryStrip{tblBlue}{tblBlueTint}{\leadin{tblBlue}{Summary and trade-offs:} Efficient architectures can reduce long-context prefill $t_{\rm pre}$, KV cache $m_{\rm kv}$, and MoE total weights $m_w^{\rm total}$ (\qone), though exact recall may require hybrid attention (\qtwo). Post-hoc retrofits (CARE, PostNAS, REAP) can lower preparation cost $p_m$. Compatibility with KV quantization or speculation depends on the runtime (\qthree).}
\section{Inference Acceleration and Serving Systems}
\label{sec:inference_acceleration}

Unlike offline compression of static weights, inference acceleration cuts per-request compute and memory traffic at runtime, targeting the dynamic terms of Eq.~\eqref{eq:request_latency} (Fig.~\ref{fig:arch_infer}). Four families span this paradigm: prompt and visual-token compression save downstream work and can lower $t_{\rm vis}$ if applied before or during visual encoding (Section~\ref{sec:context}); KV-cache optimization can reduce storage $m_{\rm kv}$ or reads (Section~\ref{sec:kv_cache}); speculative decoding raises tokens per step $\tau$ (Section~\ref{sec:speculative}); and adaptive computation lowers output tokens $n_{\rm out}$ or skips layers in decode $t_{\rm dec}$ (Section~\ref{sec:adaptive_computation}). Underneath both paradigms, serving systems form the supporting runtime layer rather than a third paradigm, governing batch size $n_b$, prefix reuse in prefill $t_{\rm pre}$, and auxiliary overhead $t_o$ (Section~\ref{sec:serving}).

\subsection{Prompt and Visual-Token Compression}
\label{sec:context}
Long prompts, retrieved documents, and high-resolution images often contain far more tokens than the model actually needs to answer the user's question. Trimming visual tokens can lower $t_{\rm vis}(n_{\rm vis})$ only before or during visual encoding. Token pruning before LLM prefill can lower $t_{\rm pre}(n_{\rm in})$ as well as downstream KV-cache size $m_{\rm kv}$, while adding the compressor's own runtime to auxiliary overhead $t_o$. A query-conditioned compressor maps prompt $\boldsymbol{x}$ and query $\boldsymbol{q}$ under target ratio $\rho\in(0,1)$:
\begin{equation}
\widetilde{\boldsymbol{x}}=\mathcal{C}_{\boldsymbol{\psi}}(\boldsymbol{x},\boldsymbol{q}),\qquad |\widetilde{\boldsymbol{x}}|\le\rho|\boldsymbol{x}|.
\label{eq:context}
\end{equation}

\topichead{tblTeal}{Discrete token filtering}
Hard prompt compression keeps readable token substrings, so it works even with closed-source APIs and unmodified serving engines. Early methods drop predictable tokens using a small helper LM (LLMLingua~\cite{jiang2023llmlingua}). Newer methods distill fast token classifiers to reduce compressor latency $t_o$ (LLMLingua-2~\cite{pan2024llmlingua}) or filter text using lightweight attention scores (Attn-GS~\cite{zeng2026attngs}).

\topichead{tblTeal}{Query and retrieval conditioning}
Query-aware pruning can preserve evidence in retrieval-augmented generation (RAG) and long-document QA, but changing shared prefixes limits cache reuse. LongLLMLingua ranks query-relevant passages before pruning tokens~\cite{jiang2024longllmlingua}, and LCLM scales encoder--decoder prompt compression~\cite{li2026lclm}. COMI guides soft compression by marginal information gain~\cite{tang2026comi}, while ACON trims long agent histories using rules distilled from past failures~\cite{kang2026acon}.

\topichead{tblTeal}{Latent interfaces and dynamic summaries}
Soft compression packs long text into a few continuous summary vectors rather than plain words. ComprExIT coordinates cross-layer transfer so compressed meaning does not fade in deeper blocks~\cite{ye2026comprexit}. Still, 500xCompressor shows that while coarse topic understanding survives extreme ratios, fine-grained QA drops sharply once exact word anchors disappear~\cite{li2025500xcompressor}.

\topichead{tblTeal}{Visual-token reduction}
High-resolution images and video generate thousands of redundant visual tokens that bloat both visual encoding $t_{\rm vis}$ and prefill $t_{\rm pre}$. Inside the LLM decoder, FastV drops low-attention visual tokens early~\cite{chen2024fastv}, SparseVLM uses text cues to score redundancy~\cite{zhang2025sparsevlm}, and V2Drop prunes low-variation hidden states so it stays compatible with FlashAttention~\cite{chen2026v2drop}. Pre-LLM methods trim input tokens $n_{\rm in}$ even sooner via token merging (VisionZip~\cite{yang2025visionzip}), hybrid visual quantization (HTC-VLM~\cite{zhang2026htcvlm}), or learned ranking (VisionSelector~\cite{zhu2026visionselector}). Once language-side visual tokens shrink heavily, however, the vision encoder $t_{\rm vis}$ becomes the new TTFT bottleneck. This drives in-encoder merging (EarlyTom~\cite{wang2026earlytom}) and discrete visual tokenization~\cite{li2026discretetokenization}.

\SummaryStrip{tblTeal}{tblTealTint}{\leadin{tblTeal}{Summary and trade-offs:} Prompt and visual pruning cut TTFT most on long or multimodal prefills, bounded by overhead $t_o$ and vision encoders $t_{\rm vis}$ (\qone). Drops can impair optical character recognition (OCR) and spatial grounding (\qtwo); pairing language pruning with encoder merging can improve TTFT, whereas stacking with KV eviction or breaking prefix reuse conflicts (\qthree).}

\subsection{KV-Cache Optimization}
\label{sec:kv_cache}
To avoid recomputing past tokens on every generation step, LLMs save each token's key and value vectors in GPU memory. Dense full attention reads the entire cache at each step. At long sequences $n$ or high batch sizes $n_b$, reading the cache dominates decode time $t_{\rm dec}$ and storing it limits how many users fit on one GPU. For equal-length requests, let $n_{\ell h}$ count positions stored per request in layer $\ell$ and KV head $h$ of width $d_h$. With key and value bit widths $b^{\rm k}_{\ell h},b^{\rm v}_{\ell h}$ and no metadata, batch storage is
\begin{equation}
m_{\rm kv}\approx\frac{n_b}{8}\sum_{\ell,h}n_{\ell h}d_h(b^{\rm k}_{\ell h}+b^{\rm v}_{\ell h}).
\label{eq:kv_budget}
\end{equation}
This points to four levers: keeping fewer tokens $n_{\ell h}$, allocating slots unevenly across $(\ell,h)$, lowering precision $b^{\rm k},b^{\rm v}$, and compressing cache vectors into latent forms.

\topichead{tblTeal}{Token eviction and selection}
Eviction reduces $n_{\ell h}$ using cumulative attention (H$_2$O~\cite{zhang2023h2o}) or recent window scores (SnapKV~\cite{li2024snapkv}). Query-aware page selection reduces reads (Quest~\cite{tang2024quest}). Structural policies keep initial attention sinks plus a sliding window (StreamingLLM~\cite{xiao2024efficient}), or give full context only to key retrieval heads while streaming the rest (DuoAttention~\cite{xiao2025duoattention}; RazorAttention~\cite{tang2025razorattention}). For long reasoning, ThinKV adapts precision and eviction across thinking stages~\cite{ramachandran2026thinkv}. Eviction saves capacity and reads. Page selection retains the full cache.

\topichead{tblTeal}{Budget allocation}
Rather than uniform caps, allocators place KV slots where they matter most. Designs span static layer pyramids (PyramidKV~\cite{cai2025pyramidkv}), task- and layer-adaptive budgets (CAKE~\cite{qin2025cake}; DynamicKV~\cite{zhou-etal-2025-dynamickv}), head-level retrieval scores (HeadKV~\cite{fu2025not}), worst-case scoring for rare cues (DefensiveKV~\cite{feng2026defensivekv}, Table~\ref{tab:allocation}), and request caps (GVote~\cite{tang2026gvote}).

\topichead{tblTeal}{Low-bit cache}
Quantization alone retains all positions but introduces rounding error. Because keys have outlier channels while values vary by token, KIVI quantizes keys per channel and values per token~\cite{liu2024kivi}, and KVQuant adds pre-RoPE nonuniform grids with sparse outlier storage~\cite{hooper2024kvquant}. System-focused designs add fused cache kernels (QServe~\cite{lin2025qserve}; MiniKV~\cite{sharma2025minikv}), adapt layer bit widths during reasoning (AdaKVQ~\cite{zhang2026adakvq}), jointly tune rank and bits (KV-COBRA~\cite{ha2026kvcobra}), or combine PCA, quantization, and entropy coding for stored caches (KVTC~\cite{staniszewski2026kvtc}).

\topichead{tblTeal}{Latent, merged, and multimodal state}
Other methods rewrite the cache itself: Palu stores low-rank projection states~\cite{chang2025palu}, attention matching fits compact synthetic KV pairs in closed form~\cite{zweiger2026compaction}, and VL-Cache~\cite{tu2025vl} plus FlashCache~\cite{yang2026flashcache} protect key visual states in MLLMs.

\SummaryStrip{tblTeal}{tblTealTint}{\leadin{tblTeal}{Summary and trade-offs:} KV optimization can reduce KV traffic or increase feasible batch size $n_b$ on long contexts (\qone). Quantization alone avoids premature eviction, while eviction needs nonuniform budget allocation and key-context protection (\qtwo); sparse or low-bit KV pairs well with 4-bit weights, while stacking eviction and quantization risks distortion (\qthree).}

\subsection{Speculative Decoding}
\label{sec:speculative}
Autoregressive decoding needs one target pass per token after the first. Speculative decoding eases this bottleneck by drafting several tokens for parallel verification in one target pass. Verification contributes to $t_{\rm dec}$, while drafting and tree management contribute to $t_o$. Given target probabilities $\mathcal{P}_i$ and draft probabilities $\mathcal{Q}_i$, exact speculative sampling accepts draft token $\hat y_i$ with probability $a_i$ and resamples from residual $\mathcal{R}_j(z)$ at the first rejection $j$~\cite{leviathan2023fast}:
{\medmuskip=2mu\thickmuskip=2.5mu
\begin{equation}
a_i = \min\!\left(1,\frac{\mathcal{P}_i(\hat y_i)}{\mathcal{Q}_i(\hat y_i)}\right),\;
\mathcal{R}_j(z) = \frac{[\mathcal{P}_j(z)-\mathcal{Q}_j(z)]_+}{\sum_v [\mathcal{P}_j(v)-\mathcal{Q}_j(v)]_+}.
\label{eq:speculative}
\end{equation}}
If all proposals pass, sample one extra target token. The mean output $\tau$ includes the correction or extra token. Exact sampling preserves the current target distribution.

\topichead{tblTeal}{External drafts, feature heads, and parallel drafting}
Early designs run a separate small draft model~\cite{leviathan2023fast}. Feature-reusing drafters avoid a second backbone by attaching lightweight prediction heads directly to the target model: Medusa predicts several tokens in parallel~\cite{cai2024medusa}, EAGLE drafts from features using a static tree and EAGLE-2 adapts the tree to context~\cite{li2024eagle,li2024eagle2}, and EAGLE-3 fuses multi-layer features with multi-step training to improve acceptance~\cite{li2025eagle3}. Newer methods remove draft--verify wait bubbles via pipelining (PEARL~\cite{liu2025pearl}), one-pass block-diffusion drafting (DFlash~\cite{chen2026dflash}), and parallel pre-drafting across branches on extra hardware (SSD~\cite{kumar2026speculative}).

\topichead{tblTeal}{Candidate geometry, long context, and batch scaling}
Tree verification tests several candidate paths at once (SpecInfer~\cite{miao2024specinfer}), SpecDec++ adjusts draft length by confidence~\cite{huang2025specdec}, and LongSpec supports constant-memory drafting on long prompts~\cite{yang2026longspec}. Lossy relaxations, such as semantic judges (Judge Decoding~\cite{bachmann2025judge}) or step-level MLLM speculation (DREAM-R~\cite{hu2026dreamr}), accept more tokens but break exact equivalence and need clear quality limits. At large batch sizes, MagicDec keeps gains alive on long memory-bandwidth-bound prompts using sparse-KV drafts~\cite{sadhukhan2025magicdec}, while ECHO dynamically caps verification work when large batches turn compute-bound~\cite{hu2026echo}.

\topichead{tblTeal}{Retrieval drafting and online test-time adaptation}
On repetitive code, editing, and agent workloads, training-free suffix matching copies high-acceptance drafts directly from context or history (SuffixDecoding~\cite{oliaro2025suffix}). SwitchSD blends neural drafting with context copying~\cite{eisenstadt2026switchsd}, and OnlineSPEC uses verification feedback to update the drafter online~\cite{qian2026onlinespec}.

\SummaryStrip{tblTeal}{tblTealTint}{\leadin{tblTeal}{Summary and trade-offs:} Exact speculative decoding raises tokens per step $\tau$ at low batch $n_b$ or long memory-bandwidth-bound context $n$ without changing target weights, yet stalls once large batches saturate compute unless verification is bounded (\qone). Exact verification preserves the target distribution (\qtwo), while pairing with quantized targets requires checking auxiliary overhead $t_o$ (\qthree).}

\subsection{Adaptive Computation}
\label{sec:adaptive_computation}
Token predictions and user queries vary substantially in difficulty: routine continuations or simple factual queries demand far less computation than multi-step mathematical proofs. Adaptive computation exploits this heterogeneity by dynamically adjusting layer depth, model capacity, or reasoning-chain length~\cite{han2022dynamic}. This reduces decode time $t_{\rm dec}$ or output length $n_{\rm out}$ while adding gating or routing overhead to $t_o$. Let $\mathcal{P}_t^\ell$ be the predicted token distribution at layer $\ell$ for prefix $\boldsymbol{c}_t$. Exit at the first layer meeting $\gamma_{\rm exit}$ or use the final layer $n_\ell$.
\begin{equation}
\ell_t^\star=\min\!\left(\{n_\ell\}\cup\{1\le\ell<n_\ell:\mathcal{F}_{\rm conf}(\mathcal{P}_t^\ell)\ge\gamma_{\rm exit}\}\right).
\label{eq:early_exit}
\end{equation}
Unverified early exits alter the output distribution and leave later layers missing KV states.

\topichead{tblTeal}{Confidence exits and shallow verification}
Direct exits commit answers at shallow layers using confidence scores (CALM~\cite{schuster2022confident}), online thresholds (UAT~\cite{bajpai2025uat}), or trial-answer checks during reasoning (DEER~\cite{yang2026deer}). To avoid sudden quality drops and missing KV entries, self-speculative methods verify shallow drafts with the rest of the same model (LayerSkip~\cite{elhoushi2024layerskip}) or pair drafts with dynamic model switching (SPECS~\cite{cemri2026specs}).

\topichead{tblTeal}{Dynamic depth and layer skipping}
Other approaches skip blocks or tokens directly: System-1.5 learns depth shortcuts~\cite{wang2025system15}, LazyLLM skips less important context tokens across prefill layers~\cite{fu2024lazyllm}, Mixture-of-Recursions shares weights across routed recursion depths~\cite{bae2025mor}, and PoLar decides per input which layer segments to skip or repeat~\cite{li2026polar}.

\topichead{tblTeal}{Model routing and reasoning-length control}
Elastic nested submodels (MatFormer~\cite{kudugunta2024matformer}), learned routers (RouteLLM~\cite{ong2025routellm}), and joint model/exit selectors (HELIOS~\cite{kumar2026helios}) send simple queries to cheaper paths upfront. For reasoning LLMs that tend to overthink~\cite{liu2026efficientreasoning,sui2025stop}, early-stopping policies use bandit discriminators (REFRAIN~\cite{sun2026refrain}) or confidence/entropy rules (ASAG~\cite{li2026asag}). Length controllers trim chains to target ratios (TokenSkip~\cite{xia2025tokenskip}), penalize extra tokens after the first correct answer (DECS~\cite{jiang2026overthinking}), or escalate only hard reasoning steps to a larger model (TRIM~\cite{kapoor2026trim}).

\SummaryStrip{tblTeal}{tblTealTint}{\leadin{tblTeal}{Summary and trade-offs:} Adaptive computation trims output length $n_{\rm out}$ and depth on mixed queries and extended reasoning chains, though uneven paths hurt GPU batching (\qone). Hard reasoning requires self-speculative verification or calibrated gates to prevent premature collapse (\qtwo), and length control composes cleanly with quantization and KV compression (\qthree).}

\subsection{Serving Systems}
\label{sec:serving}
Rather than a tenth algorithmic family, serving systems form the supporting runtime layer that determines how well both model compression and inference acceleration pay off in practice. They govern batch size $n_b$, prefix reuse in prefill $t_{\rm pre}$, kernel speed, and scheduling overhead $t_o$ in Eq.~\eqref{eq:request_latency}.

\topichead{tblAmber}{Memory management and customizable kernel engines}
PagedAttention breaks the KV cache into fixed-size pages to reduce fragmentation and support larger batches $n_b$~\cite{kwon2023efficient}. FlashInfer offers fast, customizable sparse and low-bit attention kernels~\cite{ye2025flashinfer}, while Jenga manages mixed cache formats across hybrid SSM--attention and multimodal models~\cite{zhang2025jenga}.

\begin{figure*}[t]
\centering
\includegraphics[width=\textwidth]{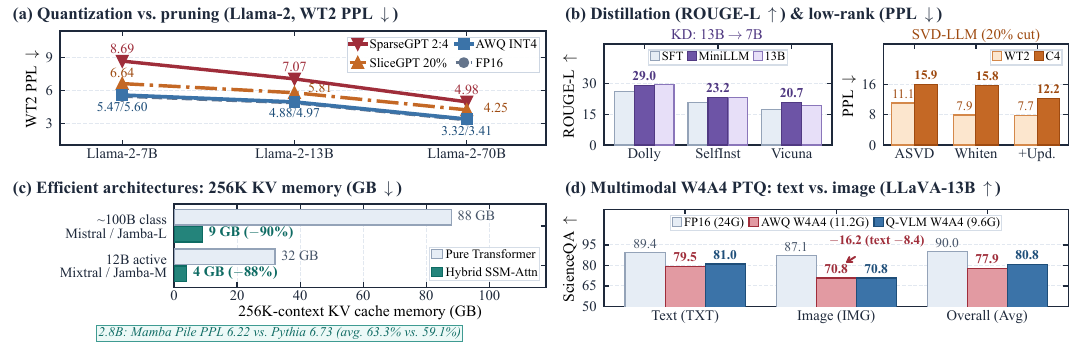}
\caption{Reported compression results (Section~\ref{sec:model_compression}): (a)~quantization vs.\ pruning on Llama-2~\cite{lin2024awq,frantar2023sparsegpt,ashkboos2024slicegpt}; (b)~on-policy distillation (LLaMA-13B$\to$7B~\cite{gu2024minillm}) and 20\% low-rank recovery (LLaMA-7B~\cite{wang2025svdllm}); (c)~256K-context KV memory of hybrid SSM--attention vs.\ Transformers~\cite{lenz2025jamba} and Mamba vs.\ Pythia~\cite{gu2024mamba}; (d)~multimodal W4A4 PTQ on LLaVA-v1.3-13B (ScienceQA~\cite{wang2024q}). Losses compare Q-VLM with FP16.}
\label{fig:perf_compression}
\end{figure*}

\topichead{tblAmber}{Batch scheduling and prefill--decode disaggregation}
Long prefills can stall active decoding steps on the same GPU. Sarathi-Serve solves this by splitting prefills into chunks interleaved with decoding~\cite{agrawal2024sarathi}. Disaggregated engines, including DistServe~\cite{zhong2024distserve}, Splitwise~\cite{patel2024splitwise}, and Mooncake's distributed KV pool~\cite{qin2025mooncake}, run prefill and decode on separate GPU pools to prevent interference. PLA-Serve~\cite{she2026plaserve} and Libra~\cite{ruan2026libra} switch dynamically between shared and split pools as traffic shifts.

\topichead{tblAmber}{Prefix reuse, tiered caching, and algorithm--system co-design}
Chat sessions, shared system prompts, and agent pipelines repeatedly process the same prefixes. SGLang stores shared KV prefixes in a radix tree for instant reuse~\cite{zheng2024sglang}, CacheBlend reuses non-prefix RAG chunks with light recomputation~\cite{yao2025cacheblend}, and Strata speeds up multi-tier long-context caching~\cite{xie2026strata}. Higher up the stack, Agentix schedules multi-step agent programs~\cite{luo2026agentix}, while SparseSpec co-designs sparse attention with speculative decoding for long reasoning~\cite{zhao2026sparsespec}.

\SummaryStrip{tblAmber}{tblAmberTint}{\leadin{tblInk}{Summary and trade-offs:} Serving systems often determine whether algorithmic savings turn into real end-to-end speedups. Without paged KV memory, batch-aware scheduling, and efficient low-bit or sparse kernels, memory fragmentation and fallback code can offset model compression or inference acceleration gains and inflate auxiliary overhead $t_o$ (\qone, \qthree). Separating prefill and decode lets operators tune TTFT and TPOT independently, while prefix reuse skips repeated prefill $t_{\rm pre}$ work, meaning query-specific prompt rewrites can conflict by breaking prefix matches (\qthree; Section~\ref{sec:hybrid}).}

\begin{figure*}[t]
\centering
\includegraphics[width=\textwidth]{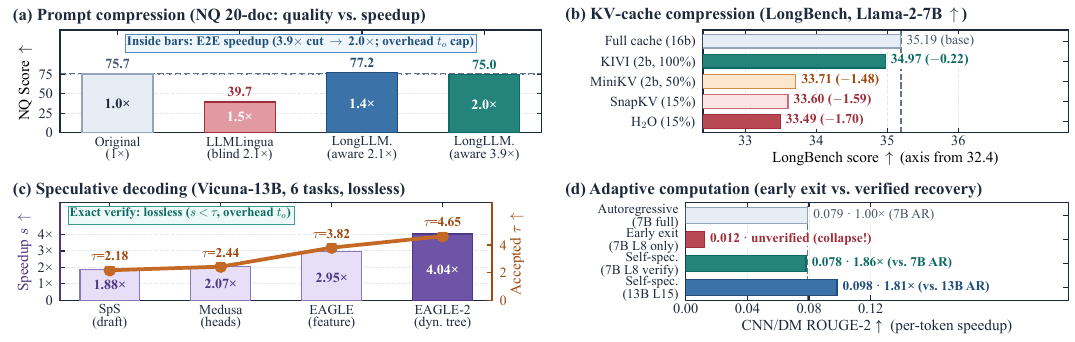}
\caption{Reported acceleration results (Section~\ref{sec:inference_acceleration}): (a)~prompt compression on Natural Questions 20-doc~\cite{jiang2023llmlingua,jiang2024longllmlingua}; (b)~KV-cache optimization on LongBench (Llama-2-7B~\cite{sharma2025minikv,liu2024kivi,zhang2023h2o,li2024snapkv}); (c)~observed speculative speedup and mean acceptance length on Vicuna-13B at $T=0$~\cite{leviathan2023fast,cai2024medusa,li2024eagle,li2024eagle2}; (d)~adaptive early exit vs.\ self-speculative verification on Llama-2 CNN/DM~\cite{elhoushi2024layerskip}.}
\label{fig:perf_acceleration}
\end{figure*}

\begin{figure*}[t]
\centering
\includegraphics[width=\textwidth]{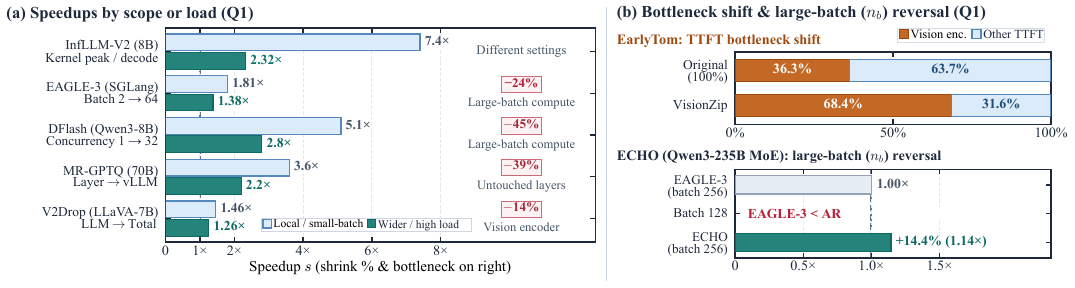}
\caption{End-to-end serving boundaries (Q1~\cite{zhao2026infllmv2,egiazarian2026microscaling,chen2026v2drop,wang2026earlytom,li2025eagle3,chen2026dflash,hu2026echo}): (a)~speedups by scope or load (Appendix Table~\ref{tab:supp_anchors}). Percentages show relative changes in speedup. (b)~vision share of TTFT with VisionZip (top) and ECHO throughput relative to EAGLE-3 at batch 256 (bottom, with batch 128 shown separately).}
\label{fig:e2e_boundaries}
\end{figure*}

\section{Empirical Comparison and End-to-End Serving Boundaries}
\label{sec:evidence_normalization}
Building on the nine method families and serving systems reviewed in Sections~\ref{sec:model_compression}--\ref{sec:inference_acceleration}, this section summarizes study-specific results for text and multimodal workloads (Figs.~\ref{fig:perf_compression}--\ref{fig:spec_batching}). We first distill core efficiency and capability patterns (Section~\ref{sec:perf_compression}) and then derive three end-to-end serving boundaries governing paradigm selection across deployment regimes (Section~\ref{sec:module_e2e}).

\subsection{Core Empirical Patterns Across Both Paradigms}
\label{sec:perf_compression}\label{sec:perf_acceleration}
Published comparisons for model compression (Fig.~\ref{fig:perf_compression}) and inference acceleration (Fig.~\ref{fig:perf_acceleration}) reveal two efficiency and three capability patterns:

{\clubpenalty=10000
\subbar{tblBlue}{Efficiency patterns:}
\noindent\ccnum{tblBlue}{1}~\leadin{tblBlue}{The efficiency gains of the two paradigms overlap. In addition to reducing static model costs, model compression can substantially lower dynamic per-request costs (Figs.~\ref{fig:perf_compression}(b)--(d), \ref{fig:perf_acceleration}(a), (c)).} Quantization, pruning, low-rank decomposition, and distillation can reduce weight storage or computation (Q-VLM W4A4 cuts LLaVA-13B inference memory from 24\,GB to 9.6\,GB; on-policy distillation lets a 7B student beat its 13B teacher on Vicuna)~\cite{lin2024awq,wang2024q,gu2024minillm,deepseekai2025r1,zhao2026selfdistilled}. Inference acceleration can reduce runtime tokens, cache reads, or decode steps (EAGLE-2 reaches 4.04$\times$ on Vicuna-13B)~\cite{jiang2024longllmlingua,li2024eagle2}, whereas KV memory at 256K is 88\,GB for Mistral-Large-2 versus 9\,GB for Jamba-1.5-Large~\cite{lenz2025jamba,gu2024mamba,deepseekai2024v2,lahoti2026mamba3}.

\vspace{1.0pt}\noindent\ccnum{tblBlue}{2}~\leadin{tblBlue}{Observed speedups fall below raw reduction ratios (Fig.~\ref{fig:perf_acceleration}(a), (c)).} Because online filtering, drafting, and verification sit on the critical path, a 3.9$\times$ LongLLMLingua prompt cut yields 2.0$\times$ end-to-end speedup~\cite{jiang2024longllmlingua,pan2024llmlingua}, and EAGLE-2 reports a mean acceptance length of 4.65 yet achieves 4.04$\times$ wall-clock gain~\cite{li2024eagle2}.

\subbar{tblTeal}{Capability patterns:}
\noindent\ccnum{tblTeal}{1}~\leadin{tblTeal}{Keeping full structure at lower precision or with full-model verification can outperform direct deletion (Figs.~\ref{fig:perf_compression}(a)--(b), \ref{fig:perf_acceleration}(a)--(c)).} Four-bit AWQ increases perplexity by 0.09--0.13 on Llama-2 7B--70B~\cite{lin2024awq,frantar2023optq}, full-position 2-bit KV caches lose only 0.22 LongBench points~\cite{sharma2025minikv,liu2024kivi,chang2025palu}, and exact speculative decoding is lossless~\cite{li2024eagle2}. Direct deletion---2:4 or 20\% structured pruning, naive low-rank truncation, $2.1\times$ query-blind prompt trimming (75.7 to 39.7 on Natural Questions), or permanent KV eviction---can reduce quality without guidance or repair~\cite{frantar2023sparsegpt,ashkboos2024slicegpt,wang2025svdllm,jiang2024longllmlingua}.

\vspace{1.0pt}\noindent\ccnum{tblTeal}{2}~\leadin{tblTeal}{Crossing limits or skipping verification can cause sharp losses (Fig.~\ref{fig:perf_acceleration}(d)).} On 7B, unverified LayerSkip exit at layer 8 lowers ROUGE-2 from 0.079 to 0.012, whereas self-speculative verification restores 0.078 at $1.86\times$ per-token speedup over AR~\cite{elhoushi2024layerskip}; similar cliffs hit sub-2-bit quantization, heavy layer pruning, and premature reasoning stops~\cite{lu2026reassessing,shi2026collapse,liu2025paretoq,okoshi2026ultralowbit,sun2026refrain}.

\vspace{1.0pt}\noindent\ccnum{tblTeal}{3}~\leadin{tblTeal}{Averages can hide localized skill losses (Fig.~\ref{fig:perf_compression}(d)).} Relative to FP16 on LLaVA-13B, Q-VLM W4A4 loses 9.2 percentage points overall on ScienceQA, yet the image-context subset drops 16.2 points---nearly twice the 8.4-point text-context loss~\cite{wang2024q}.\par}

\subsection{End-to-End Serving Boundaries}
\label{sec:module_e2e}
\begin{figure*}[t]
\centering
\includegraphics[width=\textwidth]{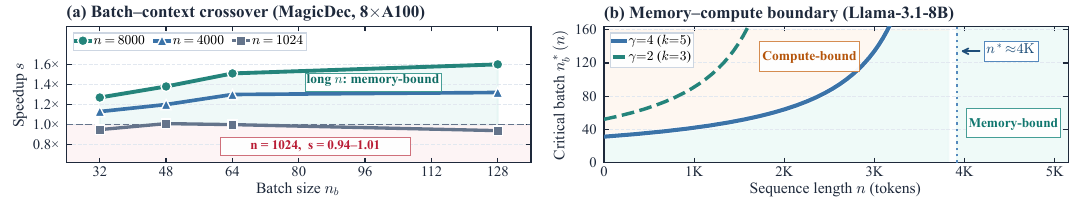}
\caption{Batch-size and context-length crossover for speculative decoding in decode time $t_{\rm dec}$ (Eq.~\eqref{eq:request_latency}), with draft length $\gamma$ and $k=\gamma+1$ verification positions: (a)~MagicDec speedup vs.\ batch size (Llama-2-7B-32K, $\gamma=2$, 8$\times$A100~\cite{sadhukhan2025magicdec}); (b)~verification boundary for Llama-3.1-8B (BF16, A100, Appendix Eq.~\eqref{eq:s1_crossover}), with $n^\star\approx4$K for $\gamma=4$.}
\label{fig:spec_batching}
\end{figure*}
Analyzing end-to-end performance via Eq.~\eqref{eq:request_latency} and GPU memory $m_w^{\rm total}+m_{\rm kv}\le m_{\max}$ explains why isolated speedups narrow in production (Figs.~\ref{fig:e2e_boundaries}--\ref{fig:spec_batching}) through three serving boundaries:

{\clubpenalty=10000
\vspace{1.0pt}\noindent\ccnum{tblBlue}{1}~\leadin{tblBlue}{Boundary~1 (GPU memory capacity): check whether weights alone fit.} Since runtime acceleration leaves resident weights $m_w^{\rm total}$ untouched, dense or MoE models with $m_w^{\rm total}>m_{\max}$ require compression for full single-GPU residency---4-bit quantization, expert pruning, shared-basis low-rank cuts, or distillation---to fit with room for KV caches~\cite{egiazarian2026microscaling,lasby2026reap}.

\vspace{1.0pt}\noindent\ccnum{tblBlue}{2}~\leadin{tblBlue}{Boundary~2 (Untouched stages and bottleneck shifting): speeding up one stage is capped by remaining stages and overhead $t_o$.} In Fig.~\ref{fig:e2e_boundaries}(a), InfLLM-V2 achieves a 7.4$\times$ kernel peak and 2.32$\times$ decode speedup in different settings. MR-GPTQ reaches 3.6$\times$ per layer and 2.2$\times$ in vLLM. V2Drop achieves 1.46$\times$ for the LLM and 1.26$\times$ over the full benchmark~\cite{zhao2026infllmv2,egiazarian2026microscaling,chen2026v2drop}. Cutting one stage shifts latency elsewhere: VisionZip raises the untouched vision encoder's TTFT share from 36.3\% to 68.4\% (Fig.~\ref{fig:e2e_boundaries}(b))~\cite{yang2025visionzip,wang2026earlytom}, and weight compression alone cannot reduce thousands of reasoning decode steps.

\vspace{1.0pt}\noindent\ccnum{tblBlue}{3}~\leadin{tblBlue}{Boundary~3 (Batch-size and context-length crossover): batch size and context length $(n_b, n)$ flip memory-bandwidth-bound and compute-bound regimes.} \label{sec:rq2} At small batches, weight and KV reads often limit decoding, favoring quantization and speculation. Larger batches with short contexts can make verification compute-bound, eroding gains (Fig.~\ref{fig:spec_batching}(b)). On MT-Bench, EAGLE-3 throughput relative to SGLang without speculation falls from 1.81$\times$ to 1.38$\times$ as batch size grows from 2 to 64. On Qwen3-235B at batch 256, ECHO reallocates the verification budget and improves throughput by 14.4\% over EAGLE-3 (Fig.~\ref{fig:e2e_boundaries})~\cite{li2025eagle3,chen2026dflash,hu2026echo}. As contexts grow, rising KV traffic can make verification bandwidth-bound again (MagicDec recovers 1.60$\times$ at context $n=8000$, batch $n_b=128$)~\cite{sadhukhan2025magicdec}.\par}

\vspace{1.2pt}\noindent Together, these boundaries clarify paradigm selection across Section~\ref{sec:cost_model}'s four deployment dimensions (\qone) and all nine method families:
\begin{list}{\textcolor{tblBlue}{$\bullet$}}{\setlength{\leftmargin}{10pt}\setlength{\labelwidth}{6pt}\setlength{\labelsep}{4pt}\setlength{\itemsep}{0.8pt}\setlength{\topsep}{1.0pt}\setlength{\parsep}{0pt}}
\item \leadin{tblTeal}{Architecture (dense vs.\ MoE):} If weights alone exceed $m_{\max}$, compress, shard or offload them~\cite{egiazarian2026microscaling,lasby2026reap}; once resident, small-batch MoE speed tracks active weights $m_w^{\rm act}$, while high-batch short-context serving can become compute-bound.
\item \leadin{tblTeal}{Batch size (small vs.\ large):} Small batches favor 4-bit weights, distilled students, and exact speculative decoding; high batches on short prompts favor W8A8/FP8 weight--activation quantization, structured or 2:4 pruning, or capped speculation~\cite{lin2025qserve,huang2026deterministic,hu2026echo}.
\item \leadin{tblTeal}{Context and output length:} Long contexts favor hybrid state-space or MLA architectures, KV-cache or prompt compression, and long-context speculation; exact speculation can reduce target passes, while adaptive stopping can reduce $n_{\rm out}$~\cite{ramachandran2026thinkv,jiang2026overthinking,lenz2025jamba,deepseekai2024v2}.
\item \leadin{tblTeal}{Modality (text vs.\ multimodal):} Visual encoding $t_{\rm vis}$ and prefill $t_{\rm pre}$ can dominate TTFT. Depending on the bottleneck, consider visual-token pruning, vision-encoder merging, and modality-balanced quantization~\cite{yang2025visionzip,wang2026earlytom}.
\end{list}
\noindent Across all four dimensions, real wall-clock speedups depend on serving systems---paged KV memory, batch-aware scheduling, prefill--decode disaggregation, prefix reuse, and native fused kernels---to keep overhead $t_o$ below latency saved~\cite{kwon2023efficient,zheng2024sglang,xie2026strata}.

\section{Capability Preservation and Cross-Family Composition}
\label{sec:crossfamily}
\begin{figure*}[t]
\centering
\includegraphics[width=\textwidth]{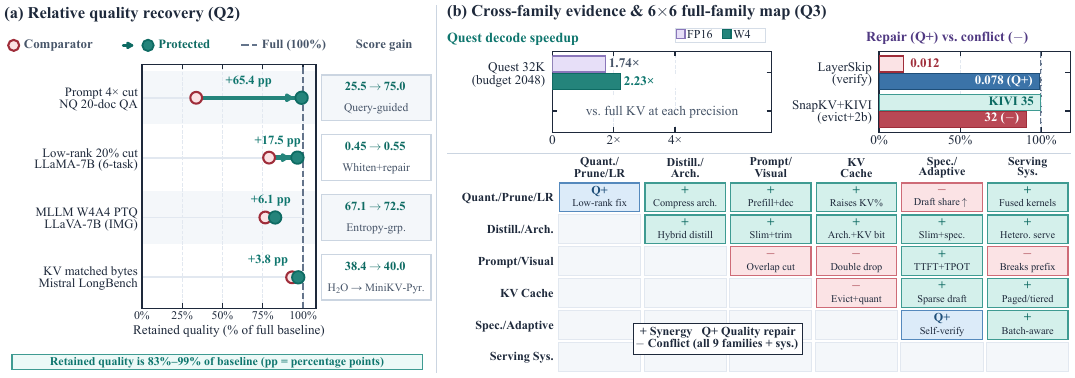}
\caption{Empirical synthesis of Section~\ref{sec:crossfamily}: (a)~quality relative to full baselines (Q2~\cite{jiang2024longllmlingua,wang2025svdllm,wang2024q,sharma2025minikv}). KV methods use similar cache sizes. (b)~Quest at two weight precisions~\cite{tang2024quest}, LayerSkip relative to AR (0.079)~\cite{elhoushi2024layerskip}, SnapKV plus KIVI relative to KIVI ($\approx35$)~\cite{sharma2025minikv}, and 6$\times$6 grouped interaction matrix (Q3~\cite{zhang2024lqer,lin2024awq,li2024eagle2,pan2024llmlingua,zheng2024sglang}).}
\label{fig:alloc_synergy}
\end{figure*}

Beyond single-method speedups and serving boundaries (Section~\ref{sec:evidence_normalization}), production deployment hinges on two cross-cutting challenges across all nine method families. Section~\ref{sec:allocation} links two degradation mechanisms and an evaluation blind spot to three defenses and six allocation levels (Table~\ref{tab:allocation}, Fig.~\ref{fig:alloc_synergy}(a)), while Section~\ref{sec:hybrid} distills cross-family composition principles and a grouped interaction map (Fig.~\ref{fig:alloc_synergy}(b)).

\subsection{Capability Degradation and Preservation Strategies}
\label{sec:allocation}\label{sec:avg_vs_cap}
\begin{table*}[t]
\caption{Nonuniform capability-preserving budget allocation across six granularities covering all nine method families (recovery in Fig.~\ref{fig:alloc_synergy}(a)).}
\label{tab:allocation}
\centering\scriptsize\TableStyle\setlength{\tabcolsep}{2.5pt}
\begin{tabularx}{\textwidth}{Y{0.52}Y{0.94}Y{0.68}Y{1.86}}
\toprule\rowcolor{tblBlueLight}
\TblHead{Granularity} & \TblHead{Method families covered} & \TblHead{Sensitivity signal} & \TblHead{Representative methods}\\
\midrule
\textcolor{tblBlue!88!black}{\textbf{Layer / block}} & Quantization, low-rank, KV cache, pruning & Layer sensitivity & SliM-LLM, Dobi-SVD, KVTuner, PyramidKV~\cite{huang2025slimllm,wang2025dobi,li2025kvtuner,cai2025pyramidkv}\\
\rowcolor{tblStripe}
\textcolor{tblBlue!88!black}{\textbf{Head / channel}} & Quantization, pruning, KV cache, efficient arch. & Outliers \& retrieval heads & OWQ, FLAP, RazorAttention, DefensiveKV, CARE~\cite{lee2024owq,an2024fluctuation,tang2025razorattention,feng2026defensivekv,zhou2026care}\\
\textcolor{tblBlue!88!black}{\textbf{MoE expert}} & Pruning, low-rank, efficient arch. & Skewed expert routing & MC-SMoE, REAP, MoE-SVD, Ada-K~\cite{li2024mcsmoe,lasby2026reap,li2025moe,yue2024ada}\\
\rowcolor{tblStripe}
\textcolor{tblBlue!88!black}{\textbf{Token / modality}} & Prompt/visual, KV cache, quantization, distillation & Query evidence \& modality & LongLLMLingua, VisionZip, ThinKV, MBQ, TSD-KD~\cite{jiang2024longllmlingua,yang2025visionzip,ramachandran2026thinkv,li2025mbq,kim2026tsdkd}\\
\textcolor{tblBlue!88!black}{\textbf{Request / step}} & Adaptive computation, speculative, quantization & Difficulty, confidence, batch & LayerSkip, TRIM, ECHO, MatFormer, Any-Precision~\cite{elhoushi2024layerskip,kapoor2026trim,hu2026echo,kudugunta2024matformer,park2024anyprecision}\\
\rowcolor{tblStripe}
\textcolor{tblBlue!88!black}{\textbf{Block architecture}} & Distillation, pruning, efficient arch. & Block latency \& recall & Sheared LLaMA, Puzzle, Jet-Nemotron, Jamba~\cite{xia2024sheared,bercovich2025puzzle,gu2025jetnemotron,lenz2025jamba}\\
\bottomrule
\end{tabularx}
\end{table*}
Understanding how to preserve reasoning, long-range recall, and visual perception across all nine families (\qtwo) starts by identifying two mechanisms of degradation and one evaluation blind spot, followed by three matching defenses:

{\clubpenalty=10000
\subbar{tblAmber}{Why can capabilities collapse unnoticed?}
\vspace{1.0pt}\noindent\ccnum{tblAmber}{1}~\leadin{tblAmber}{Mechanism~1 (Sparse critical structures): uniform cuts and biased calibration can damage vital units.} Only a small fraction of outlier channels, retrieval heads, hot experts, and factual or visual anchors drives core skills. Uniform pruning or naive low-rank truncation removes sensitive directions~\cite{ashkboos2024slicegpt,wang2025svdllm}; text-heavy calibration skews multimodal quantization noise onto sparse visual features (Fig.~\ref{fig:perf_compression}(d))~\cite{wang2024q,li2025mbq}; fixed-size recurrent states crowd out exact recall~\cite{bick2026retrieval}; and query-blind prompt trimming or average-score KV eviction drops rare clues needed later (Fig.~\ref{fig:perf_acceleration}(a)--(b))~\cite{jiang2024longllmlingua,feng2026defensivekv}.

\vspace{1.0pt}\noindent\ccnum{tblAmber}{2}~\leadin{tblAmber}{Mechanism~2 (Autoregressive error accumulation): crossing limits or skipping verification can cause abrupt collapse.} Because each token conditions all future steps, small errors can compound across layers and reasoning chains. Sub-2-bit quantization, sensitive layer pruning, and offline distillation exposure bias can disrupt intermediate reasoning~\cite{lu2026reassessing,shi2026collapse,liu2025paretoq,okoshi2026ultralowbit,gu2024minillm}; unverified early exit can derail output (Fig.~\ref{fig:perf_acceleration}(d))~\cite{elhoushi2024layerskip}, and premature stopping truncates reasoning~\cite{sun2026refrain,jiang2026overthinking}, whereas full-model speculative verification stays lossless (Fig.~\ref{fig:perf_acceleration}(c))~\cite{li2024eagle2}.

\vspace{1.0pt}\noindent\ccnum{tblAmber}{3}~\leadin{tblAmber}{Evaluation blind spot: averages can mask localized losses.} On ScienceQA, averaging across all questions dilutes the larger accuracy drop on those with image context (Fig.~\ref{fig:perf_compression}(d)). Test retrieval, math, calibration, OCR, and grounding separately where relevant~\cite{wang2024q,zhang2025sparsevlm,yang2025visionzip}.

\subbar{tblTeal}{Matching capability-preserving defenses:}
\vspace{1.0pt}\noindent\ccnum{tblTeal}{1}~\leadin{tblTeal}{Addressing Mechanism~1: protect sparse critical units via nonuniform and workload-adaptive allocation across six granularities (Table~\ref{tab:allocation}).} Allocators assign precision, rank, cache capacity, and compute steps by worst-case risk, error sensitivity, routing frequency, or step difficulty~\cite{feng2026defensivekv,hu2026saessvd,li2025kvtuner,zhou2026care}:
\begin{list}{\textcolor{tblTeal}{$\bullet$}}{\setlength{\leftmargin}{10pt}\setlength{\labelwidth}{6pt}\setlength{\labelsep}{4pt}\setlength{\itemsep}{0.6pt}\setlength{\topsep}{0.8pt}\setlength{\parsep}{0pt}}
\item \emph{Layers, heads, and channels:} protecting boundary layers, outlier channels, and retrieval heads can preserve quality. At similar cache sizes, H$_2$O and MiniKV-Pyramid score 38.40 and 39.97 on Mistral-7B LongBench (97.0\% retained by the latter)~\cite{lee2024owq,huang2025slimllm,cai2025pyramidkv,sharma2025minikv,tang2025razorattention,fu2025not}.
\item \emph{MoE experts and architectures:} keeping hot experts while pruning or sharing cold bases can save memory~\cite{lu2024notallexperts,li2024mcsmoe,lasby2026reap}, and interleaving sparse attention into state-space models can improve recall~\cite{xia2024sheared,bercovich2025puzzle,gu2025jetnemotron,bick2026retrieval}.
\item \emph{Tokens and modalities:} query-guided selection and modality weighting can protect key evidence. LLaVA-7B ScienceQA IMG rises from 67.1 with AWQ to 72.5 with Q-VLM. On Natural Questions (NQ), LLMLingua scores 25.5 at $3.8\times$ and LongLLMLingua 75.0 at $3.9\times$~\cite{ramachandran2026thinkv,wang2024q,li2025mbq,jiang2024longllmlingua}.
\item \emph{Requests and steps (online adaptation):} online controllers shift KV budgets between thinking and answer phases~\cite{zhou-etal-2025-dynamickv,ramachandran2026thinkv}, scale active MoE experts or depth on harder steps~\cite{yue2024ada,kudugunta2024matformer,kapoor2026trim}, and adjust verification depth or weight precision as concurrency shifts (Table~\ref{tab:allocation}, rows~3--5)~\cite{hu2026echo,park2024anyprecision}.
\end{list}

\vspace{1.0pt}\noindent\ccnum{tblTeal}{2}~\leadin{tblTeal}{Addressing Mechanism~2: add error repair, on-policy alignment, or full-model verification near limits (Fig.~\ref{fig:alloc_synergy}(a)--(b)).} Sequential whitened updates curb layerwise drift (at 20\% compression, six-task mean accuracy rises from 0.45 with ASVD to 0.55 with SVD-LLM)~\cite{wang2025svdllm}; fused low-rank branches or lightweight quantization-aware training stabilize 2--3 bit weights~\cite{zhang2024lqer,chen2025efficientqat}; on-policy rollouts and high-entropy supervision mitigate distillation exposure bias~\cite{gu2024minillm,kim2026tsdkd}; and exact or self-speculative verification catches draft and early-exit errors before output commitment~\cite{li2024eagle2,elhoushi2024layerskip}.

\vspace{1.0pt}\noindent\ccnum{tblTeal}{3}~\leadin{tblTeal}{Addressing the evaluation blind spot: require matched-budget fine-grained skill tests before deployment (Table~\ref{tab:practitioner_recipes}).} Select workload-relevant tests covering long-range recall, multi-step math and code, confidence calibration, image-context subsets, OCR, spatial grounding, and video understanding~\cite{wang2024q,li2025mbq,wang2026earlytom}.\par}

\subsection{Cross-Family Composition Principles and Interaction Map}
\label{sec:hybrid}
\begin{figure*}[t]
\centering
\includegraphics[width=\textwidth]{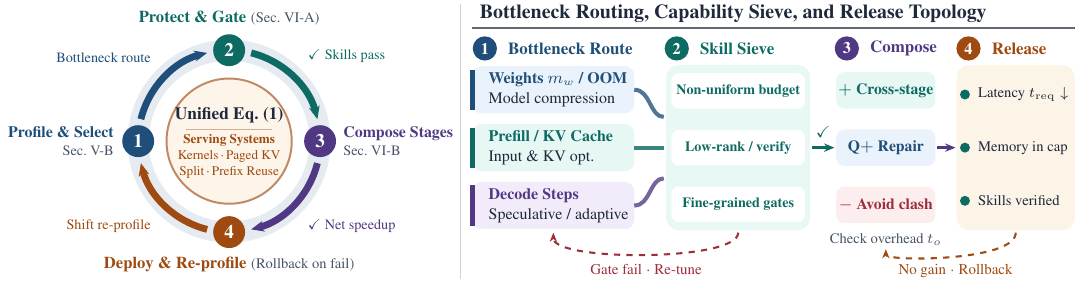}
\caption{Four-step deployment loop uniting Q1--Q3 across all nine families under Eq.~\eqref{eq:request_latency} (aligned with Section~\ref{sec:deployment_framework}): Step~1 profiles memory and latency (Q1), Step~2 adds protection, repair, and skill gates (Q2), Step~3 composes Fig.~\ref{fig:alloc_synergy}(b) stages while checking overhead $t_o$ (Q3), and Step~4 deploys and re-profiles on shifts.}
\label{fig:bottleneck_first_framework}
\end{figure*}
\begin{table*}[t]
\caption{Practical deployment quick-reference across five serving regimes (mapped from Section~\ref{sec:module_e2e}), covering all nine method families and serving systems across Q1--Q3.}
\label{tab:practitioner_recipes}
\centering\scriptsize\TableStyle\setlength{\tabcolsep}{2.5pt}
\begin{tabularx}{\textwidth}{Y{0.68}Y{0.64}Y{1.56}Y{0.76}Y{1.36}}
\toprule\rowcolor{tblBlueLight}
\TblHead{Serving regime} & \TblHead{Main bottleneck} & \TblHead{Primary method choice (Q1; all 9 families)} & \TblHead{Required skill tests (Q2)} & \TblHead{Composition \& systems (Q3 + IV-E)}\\
\midrule
\textcolor{tblBlue!90!black}{\textbf{Small-batch interactive}} & Static weights ($m_w$) & 4-bit weight quantization or distilled student; exact speculative decoding & Multi-step reasoning and calibration & Use fused low-bit kernels; monitor draft share in TPOT\\
\rowcolor{tblStripe}
\textcolor{tblBlue!90!black}{\textbf{Large batches, short contexts}} & Decode compute ($t_{\rm dec}$) & W8A8/FP8 weight--activation quantization; structured or 2:4 pruning; capped speculation & Task accuracy and tail latency & If compute-bound, favor joint quantization; chunked or split serving\\
\textcolor{tblBlue!90!black}{\textbf{Long context \& reasoning}} & KV cache ($m_{\rm kv}$) and steps ($n_{\rm out}$) & Hybrid SSM/MLA architectures; KV-cache or prompt compression; adaptive CoT control & Long-range recall, math, and code & Pair weight compression with sparse KV; validate eviction with low-bit KV\\
\rowcolor{tblStripe}
\textcolor{tblBlue!90!black}{\textbf{Multimodal visual prefill}} & Visual tokens ($n_{\rm vis}$) and encoder ($t_{\rm vis}$) & Joint visual-token pruning and in-encoder merging; modality-balanced quantization & Spatial grounding, OCR, and video & Compress both LLM tokens and encoder; heterogeneous KV and prefix reuse\\
\textcolor{tblBlue!90!black}{\textbf{Memory-capped / large MoE}} & Total stored weights ($m_w^{\rm total}$) & 4-bit weights, then KV if needed; MoE expert pruning or shared low-rank; distillation & Peak GPU memory and reasoning & Add fused low-rank repair below 4 bits; count block-scale metadata\\
\bottomrule
\end{tabularx}
\end{table*}
Because single methods can hit Boundary~2's untouched-stage ceiling or an accuracy cliff, multi-method deployment (\qthree) coordinates all nine families and serving systems using three guidelines (Fig.~\ref{fig:alloc_synergy}(b) and Appendix Table~\ref{tab:matrix_justification}).

{\clubpenalty=10000
\vspace{1.0pt}\noindent\ccnum{tblTeal}{1}~\leadin{tblTeal}{Combine complementary methods across stages to improve end-to-end efficiency (\synG{green cells $+$} in Fig.~\ref{fig:alloc_synergy}(b)).} \label{sec:rq3} When compression reduces time spent reading static weights $m_w$, unchanged dynamic stages occupy a larger share of total latency $t_{\rm req}$. Accelerating those stages can then save a larger fraction of the remaining time. At 32K context and a 2048-token budget, Quest speeds up decoding by 1.74$\times$ with FP16 weights and 2.23$\times$ with 4-bit weights, each relative to full KV at that precision~\cite{tang2024quest}. VisionZip and EarlyTom target visual-token costs at different stages~\cite{yang2025visionzip,wang2026earlytom}. Distilled students and hybrid SSM or MLA models may also benefit from KV quantization, sparse-KV drafts, adaptive length control, fused kernels, and prefill--decode splitting~\cite{lin2025qserve,sadhukhan2025magicdec,zhao2026sparsespec}.

\vspace{1.0pt}\noindent\ccnum{tblBlue}{2}~\leadin{tblBlue}{Use cross-family repair and verification near accuracy cliffs (\repB{blue cells Q+} in Fig.~\ref{fig:alloc_synergy}(b)).} Near sub-4-bit quantization, heavy structured pruning, or shallow early exiting, a complementary method can recover accuracy: low-rank residuals can correct quantization or pruning error, with fusion limiting extra traffic~\cite{zhang2024lqer,saha2024compressing,wang2025qsvd,cho2026preserve,chiang2026uniql,zhang2025oats,mozaffari2025slope,liu2026armor,chen2025efficientqat}, while early exit pairs with full-model self-speculative verification (restoring LayerSkip's ROUGE-2 from 0.012 to 0.078 at $1.86\times$ per-token speedup over AR)~\cite{elhoushi2024layerskip}.

\vspace{1.0pt}\noindent\ccnum{tblRose}{3}~\leadin{tblRose}{Avoid same-stage stacking, double lossy cuts, and system interference (\conR{red cells $-$} in Fig.~\ref{fig:alloc_synergy}(b)).} Stacking two methods on one latency term can yield diminishing returns and increase overhead $t_o$; two lossy cuts can compound recall loss (SnapKV plus 2-bit KIVI reduces LongBench from about 35 to 32, and KV eviction can remove evidence left after prompt pruning)~\cite{sharma2025minikv,pan2024llmlingua}, so test joint policies at the target budget and consider separate tokens, heads, or phases~\cite{ramachandran2026thinkv,ha2026kvcobra,yao2025tailorkv}. Quantizing only the target may raise the drafter's time share even as total latency falls~\cite{lin2024awq,li2024eagle2}, and prompt edits limit reuse beyond the unchanged prefix~\cite{zheng2024sglang}.\par}

\section{Practical Deployment Guidelines and Future Directions}
\label{sec:future_directions}
Section~\ref{sec:deployment_framework} translates Sections~\ref{sec:evidence_normalization}--\ref{sec:crossfamily} into a four-step deployment loop (Fig.~\ref{fig:bottleneck_first_framework}, Table~\ref{tab:practitioner_recipes}), and Section~\ref{sec:open_directions} builds four progressive research directions atop Steps~1--4.

\subsection{Practical Deployment Guidelines}
\label{sec:deployment_framework}
Fig.~\ref{fig:bottleneck_first_framework} and Table~\ref{tab:practitioner_recipes} organize deployment into a gated four-step loop:

{\clubpenalty=10000
\vspace{1.0pt}\noindent\ccnum{tblBlue}{1}~\leadin{tblBlue}{Step~1: Profile memory and latency, then choose the primary method (Section~\ref{sec:module_e2e}, Table~\ref{tab:practitioner_recipes}).} Measure peak GPU memory and decompose Eq.~\eqref{eq:request_latency} at target batch and context $(n_b, n)$ and modality. If weights alone exceed $m_{\max}$, reduce or distribute weights first (row~5), reserving space for KV, drafts, and workspace. If KV memory is limiting, reduce cache size or concurrency; otherwise target the dominant bottleneck across rows~1--4.

\vspace{1.0pt}\noindent\ccnum{tblBlue}{2}~\leadin{tblInk}{Step~2: Protect sensitive units and pass skill gates (Section~\ref{sec:allocation}, Tables~\ref{tab:allocation}--\ref{tab:practitioner_recipes}).} Apply nonuniform allocation across sensitive layers, channels, heads, experts, and tokens (Table~\ref{tab:allocation}), adding fused low-rank repair or exact verification near limits. Advance only after passing the relevant tests in Table~\ref{tab:practitioner_recipes} at matched budgets; otherwise retune.

\vspace{1.0pt}\noindent\ccnum{tblBlue}{3}~\leadin{tblInk}{Step~3: Compose complementary stages and verify overhead (Section~\ref{sec:hybrid}, Fig.~\ref{fig:alloc_synergy}(b)).} Once one method hits Boundary~2's plateau, pair another on a distinct Eq.~\eqref{eq:request_latency} term (\synG{green}), add repair or verification near cliffs (\repB{blue}), and avoid double lossy cuts or prefix conflicts (\conR{red}); verify throughput, TTFT, TPOT, tail latency, and overhead $t_o$ with fused kernels, paged KV, prefill--decode splitting, and prefix reuse.

\vspace{1.0pt}\noindent\ccnum{tblBlue}{4}~\leadin{tblInk}{Step~4: Deploy, monitor, and re-profile on shifts (Boundaries~2--3; Fig.~\ref{fig:bottleneck_first_framework}).} Deploy when the primary objective improves within memory, quality, and latency limits. Fig.~\ref{fig:bottleneck_first_framework} illustrates latency reduction. As optimization or workload changes shift bottlenecks, re-profile Eq.~\eqref{eq:request_latency} across batch sizes, context lengths, and modalities.\par}

\subsection{Open Challenges and Future Directions}
\label{sec:open_directions}
Turning Section~\ref{sec:deployment_framework} into an automated serving stack requires four progressive advances extending Steps~1--4:

{\clubpenalty=10000
\vspace{1.0pt}\noindent\ccnum{tblTeal}{1}~\leadin{tblTeal}{Hardware-aligned execution and unified benchmarks (extending Step~1):} Section~\ref{sec:module_e2e} shows local speedups shrink end-to-end when new formats lack native kernels and evaluations diverge. Future work must pair hardware-native fused kernels and compilers for low-bit, sparse, low-rank, and hybrid state-space formats~\cite{egiazarian2026microscaling,lin2025qserve,spector2025thunderkittens} with shared-engine benchmarks~\cite{zhong2024distserve,kwon2023efficient,ruan2026libra,zheng2024sglang} reporting batch and context $(n_b, n)$, preparation cost $p_m$, Eq.~\eqref{eq:request_latency} terms, and energy.

\vspace{1.0pt}\noindent\ccnum{tblTeal}{2}~\leadin{tblTeal}{Capability-limit theory and trustworthy evaluation (extending Step~2):} Section~\ref{sec:allocation} shows abrupt collapse behind smooth averages, yet current defenses remain empirical and rarely audit safety or hallucinations. Step~2 needs scaling and failure-limit theory predicting safe boundaries pre-deployment~\cite{liu2025paretoq,lu2026reassessing}, plus matched-budget suites testing long-context retrieval, instruction following, early-exit/stopping failures, calibration, grounding, OCR, safety, and hallucination~\cite{wang2026earlytom,wang2024q,elhoushi2024layerskip,jiang2026overthinking,bai2024longbench,hsieh2024ruler,zheng2023judging,li2024evaluating}.

\vspace{1.0pt}\noindent\ccnum{tblTeal}{3}~\leadin{tblTeal}{Efficiency-native design and cross-paradigm co-optimization (extending Step~3):} Pipelines still patch pretrained models post hoc and tune one family at a time (Table~\ref{tab:allocation})~\cite{huang2025slimllm,bercovich2025puzzle,ji2024adaptive,li2025kvtuner}. Progress needs efficiency-native architectures and pretraining~\cite{gu2025jetnemotron} with native low-bit resilience, hybrid state-space/attention routing, and verifiable exits, plus automated optimizers jointly choosing precision, topology, KV budgets, reasoning length, and draft depth under memory limit $m_{\max}$ and Eq.~\eqref{eq:request_latency} while avoiding Fig.~\ref{fig:alloc_synergy}(b) conflicts.

\vspace{1.0pt}\noindent\ccnum{tblTeal}{4}~\leadin{tblTeal}{Closed-loop adaptive serving for dynamic and agentic workloads (extending Step~4):} Production batch and context $(n_b, n)$, modalities, and reasoning phases shift across multi-turn agents, RAG pipelines, and cloud--edge hardware, outdating static setups. Engines need low-overhead ($t_o$) controllers adapting verification depth~\cite{hu2026echo}, prefill--decode splitting~\cite{ruan2026libra}, reasoning KV policies~\cite{ramachandran2026thinkv}, agentic scheduling~\cite{kang2026acon,luo2026agentix}, and calibration-free quantization under drift~\cite{muller2026sinq}, automating Fig.~\ref{fig:bottleneck_first_framework}'s loop.\par}

\section{Conclusion}
\label{sec:conclusion}
This survey examines model compression and inference acceleration through a unified analysis of latency and memory use in LLM serving. Evidence across nine method families shows that the choice depends on the dominant bottleneck. Compression is a priority when weights strain memory capacity or bandwidth, while inference acceleration is especially useful when prefill, KV cache traffic, or sequential decoding dominates. Stable averages can mask losses in reasoning, long-range recall, and visual perception, so preserving these skills calls for protecting sensitive units and testing each skill separately. Methods can reinforce each other by reducing distinct costs or correcting one another's errors. Our four-step workflow applies these insights to five representative serving scenarios.

\section*{Appendix}\label{sec:appendix}
\setlength{\dblfloatsep}{5pt plus 1pt minus 1pt}
\setlength{\dbltextfloatsep}{7pt plus 1pt minus 1pt}
\setcounter{table}{0}
\setcounter{equation}{0}
\renewcommand{\thetable}{S\arabic{table}}
\renewcommand{\theequation}{S\arabic{equation}}
\renewcommand{\theHtable}{appendix.\arabic{table}}
\renewcommand{\theHequation}{appendix.\arabic{equation}}

\subsection*{S1. Published Numerical Comparisons}
Table~\ref{tab:supp_anchors} summarizes selected comparisons for Figs.~5--8 and~9(a). ScienceQA's NAT denotes natural science. TXT and IMG denote text and image contexts and can overlap.

\begin{table*}[t]
\caption{Published comparisons across model compression, inference acceleration, and end-to-end serving boundaries, backing Figs.~5--8 and~9(a). Settings and baselines vary across studies.}
\label{tab:supp_anchors}
\centering\scriptsize\TableStyle\setlength{\tabcolsep}{3.0pt}
\begin{tabularx}{\textwidth}{@{}Y{1.02} Y{0.88} Y{1.22} Y{0.88}@{}}
\toprule\rowcolor{tblBlueLight}
\TblHead{Representative study} & \TblHead{Backbone / benchmark} & \TblHead{Reported comparisons} & \TblHead{Key observation} \\
\midrule
\rowcolor{tblBlueTint}
\multicolumn{4}{l}{\PanelHead{tblBlue}{A. Model Compression --- Static Weights \& Architecture (Figs.~5(a)--(d) and~9(a))}}\\
AWQ~\cite{lin2024awq} (INT4-g128) & Llama-2 7B / 70B (WT2 $\downarrow$) & FP16 5.47 $\to$ \hiG{5.60} (7B); 3.32 $\to$ \hiG{3.41} (70B) & Near-FP16 (7B GPTQ 5.69) \\
\rowcolor{tblStripe}
SparseGPT~\cite{frantar2023sparsegpt} / SliceGPT~\cite{ashkboos2024slicegpt} & Llama-2 7B / 70B (WT2 $\downarrow$) & 2:4 sparse \hiR{8.69} (7B); 20\% slice \hiR{6.64} / 4.25 & Retested by SliceGPT \\
MiniLLM~\cite{gu2024minillm} (On-policy KD) & LLaMA 13B$\to$7B (ROUGE-L $\uparrow$) & SFT 26.3 $\to$ \hiG{29.0} (Dolly); 17.5 $\to$ \hiG{20.7} (Vic.) & Beats 13B on Vicuna, UnNI \\
\rowcolor{tblStripe}
SVD-LLM~\cite{wang2025svdllm} (20\% low-rank) & LLaMA-7B (WT2 $\downarrow$ / GSM8K $\uparrow$) & ASVD \hiR{11.14} $\to$ \hiG{7.73} WT2; GSM8K 0.04 $\to$ \hiG{0.08} & Whitening + layer updates \\
Jamba-1.5~\cite{lenz2025jamba} / Mamba~\cite{gu2024mamba} & 256K KV / Pile 2.8B & Mixtral/Mini: 32/\hiG{4\,GB} ($-88\%$)\newline Mistral-Large-2/Large: 88/\hiG{9\,GB} ($-90\%$) & Pile PPL, Mamba vs.\ Pythia: 6.22 vs.\ 6.73 \\
\rowcolor{tblStripe}
Q-VLM~\cite{wang2024q} (Multimodal W4A4) & LLaVA-13B ScienceQA ($\uparrow$) & TXT 89.4 $\to$ 81.0 (-8.4); IMG 87.1 $\to$ \hiR{70.8} (\hiR{-16.2}) & Losses in percentage points \\
\addlinespace[1.2pt]
\rowcolor{tblTealTint}
\multicolumn{4}{l}{\PanelHead{tblTeal}{B. Inference Acceleration --- Dynamic Per-Request Compute \& KV (Figs.~6(a)--(d) and~9(a))}}\\
LongLLMLingua~\cite{jiang2024longllmlingua} ($\approx$4$\times$ cut) & NQ 20-doc, gold doc first (score $\uparrow$) & 75.7 $\to$ \hiG{75.0} at \hiG{2.0$\times$} E2E (4.1 $\to$ 2.1\,s) & Blind LLMLingua \hiR{25.5} \\
\rowcolor{tblStripe}
MiniKV-Pyr~\cite{sharma2025minikv} / KIVI~\cite{liu2024kivi} & Llama-2-7B LongBench & Full 35.19, MiniKV 33.71, Pyramid \hiG{34.65}, KIVI 34.97, H$_2$O \hiR{33.49} & Similar sizes for adaptive caches \\
EAGLE-2~\cite{li2024eagle2} (Lossless $T{=}0$) & Vicuna 7B / 13B (6 tasks) & 7B \hiG{3.39$\times$} ($\tau{=}4.68$); 13B \hiG{4.04$\times$} ($\tau{=}4.65$) & SpS: 7B 1.76$\times$, 13B 1.88$\times$ \\
\rowcolor{tblStripe}
LayerSkip~\cite{elhoushi2024layerskip} (H100 greedy) & Llama-2 7B / 13B CNN/DM & 7B L8 \hiR{0.012}$\to$\hiG{0.078} (1.86$\times$)\newline 13B L15 \hiR{0.016}$\to$\hiG{0.098} (1.81$\times$) & ROUGE-2: exit $\to$ verified \\
\addlinespace[1.2pt]
\rowcolor{tblAmberTint}
\multicolumn{4}{l}{\PanelHead{tblAmber}{C. End-to-End Serving Boundaries --- Hardware \& Engine Studies (Figs.~7(a)--(b) and~8(a))}}\\
InfLLM-V2~\cite{zhao2026infllmv2} / MR-GPTQ~\cite{egiazarian2026microscaling} & A100 8B / B200 70B vLLM & Kernel peak 7.4$\times$, decode \hiA{2.32$\times$}. Layer 3.6$\times$, vLLM \hiA{2.2$\times$} & Different scopes \\
\rowcolor{tblStripe}
V2Drop~\cite{chen2026v2drop} / EarlyTom~\cite{wang2026earlytom} & LLaVA (separate studies) & V2Drop: LLM 1.46$\times$, total \hiA{1.26$\times$} & VisionZip: encoder share of TTFT 36.3\% $\to$ \hiA{68.4\%} \\
EAGLE-3~\cite{li2025eagle3} / DFlash~\cite{chen2026dflash} / ECHO~\cite{hu2026echo} & MT-Bench / Math500 / Qwen3-235B & EAGLE-3 1.81$\to$1.38$\times$ (batch 2--64), DFlash 5.1$\to$2.8$\times$ (concurrency 1--32) & ECHO vs. EAGLE-3 1.14$\times$ (batch 256) \\
\rowcolor{tblStripe}
MagicDec~\cite{sadhukhan2025magicdec} (8$\times$A100, $\gamma{=}2$) & Llama-2-7B-32K ($n_b=128$) & $n{=}1024$ \hiR{0.94$\times$}, $n{=}8000$ \hiG{1.60$\times$} & Gain at long context \\
\bottomrule
\end{tabularx}
\TableNote{ScienceQA (13B) NAT/TXT/IMG: Q-VLM 82.55/81.03/70.82 vs.\ FP16 90.19/89.39/87.06. LayerSkip speedups compare mean time per token against same-size AR models trained without LayerSkip. Throughput is reported separately (7B: 127.9 vs.\ 62.7\,tok/s; 13B: 70.2 vs.\ 37.2\,tok/s). Fig.~\ref{fig:alloc_synergy}(a) reports scores as percentages of the full baseline. From top to bottom, comparator/protected/full scores are 25.5/75.0/75.7 (NQ), 0.45/0.55/0.57 (six-task mean), 67.13/72.48/87.65 (7B IMG), and 38.40/39.97/41.20 (Mistral-7B). Gains are in percentage points.}
\end{table*}

\begin{table*}[t]
\caption{Reported results and mechanism-based assessments for 20 active cells of the $6\times 6$ cross-family interaction matrix in Fig.~\ref{fig:alloc_synergy}(b): \pillTeal{+ Synergy} (13 pairs), \pillBlue{Q+ Repair} (2 pairs), and \pillRose{$-$ Conflict} (5 pairs).}
\label{tab:matrix_justification}
\centering\scriptsize\TableStyle\setlength{\tabcolsep}{2.8pt}
\begin{tabularx}{\textwidth}{@{}Y{0.92} C{0.68} Y{1.82} Y{0.58}@{}}
\toprule\rowcolor{tblBlueLight}
\TblHead{Method family pair} & \TblHead{Interaction regime} & \TblHead{Underlying mechanism \& representative evidence} & \TblHead{Refs.}\\
\midrule
\rowcolor{tblTealTint}
\multicolumn{4}{l}{\PanelHead{tblTeal}{A. Cross-stage and system synergy (13 pairs)}}\\
Quant./Prune/LR + Distill./Arch. & \pillTeal{+ Compress arch.} & \textbf{R}~REAP prunes experts in MoE models & \cite{deepseekai2025r1,lenz2025jamba,lasby2026reap}\\
\rowcolor{tblStripe}
Quant./Prune/LR + Prompt/Vis. & \pillTeal{+ Prefill + dec.} & \textbf{I}~Weight cuts may speed up decoding and token cuts may speed up prefill & \cite{lin2024awq,yang2025visionzip}\\
Quant./Prune/LR + KV Cache & \pillTeal{+ Lifts KV share} & \textbf{R}~Quest vs. full KV at 32K, budget 2048 (FP16 1.74$\times$, W4 2.23$\times$) & \cite{tang2024quest,lin2025qserve}\\
\rowcolor{tblStripe}
Quant./Prune/LR + Serving Sys. & \pillTeal{+ Fused kernels} & \textbf{R}~QServe combines low-bit weights with optimized kernels & \cite{lin2025qserve,kwon2023efficient,zheng2024sglang}\\
Distill./Arch. + Distill./Arch. & \pillTeal{+ Distill. + NAS} & \textbf{R}~Puzzle uses distillation to search for efficient architectures & \cite{bick2026retrieval,bercovich2025puzzle,gu2025jetnemotron}\\
\rowcolor{tblStripe}
Distill./Arch. + Prompt/Vis. & \pillTeal{+ Slim + trim} & \textbf{I}~Distilled or MoE models may benefit from prefill token pruning & \cite{gu2024minillm,yang2025visionzip}\\
Distill./Arch. + KV Cache & \pillTeal{+ Arch. + KV bit} & \textbf{I}~Low-bit KV may further reduce GQA or MLA cache costs & \cite{lenz2025jamba,deepseekai2024v2,liu2024kivi}\\
\rowcolor{tblStripe}
Distill./Arch. + Spec./Adaptive & \pillTeal{+ Slim + spec.} & \textbf{I}~Distilled students may benefit from speculation or CoT limits & \cite{deepseekai2025r1,li2024eagle2}\\
Distill./Arch. + Serving Sys. & \pillTeal{+ Split serving} & \textbf{I}~Hybrid or MoE models may benefit from separating prefill and decode & \cite{zhong2024distserve,ruan2026libra}\\
\rowcolor{tblStripe}
Prompt/Vis. + Spec./Adaptive & \pillTeal{+ Two stages} & \textbf{I}~Pruning may cut TTFT. Speculation or length control can shorten decoding & \cite{jiang2024longllmlingua,li2024eagle2}\\
KV Cache + Spec./Adaptive & \pillTeal{+ Sparse draft} & \textbf{R}~MagicDec uses a sparse draft KV cache for long contexts & \cite{sadhukhan2025magicdec,zhao2026sparsespec,ramachandran2026thinkv}\\
\rowcolor{tblStripe}
KV Cache + Serving Sys. & \pillTeal{+ Paged/tiered} & \textbf{I}~Low-bit or sparse KV may reduce traffic across cache tiers & \cite{xie2026strata,kwon2023efficient}\\
Spec./Adaptive + Serving Sys. & \pillTeal{+ Batch-aware} & \textbf{R}~ECHO allocates a shared verification budget across the batch & \cite{hu2026echo,zheng2024sglang,ruan2026libra}\\
\addlinespace[1.0pt]
\rowcolor{tblBlueTint}
\multicolumn{4}{l}{\PanelHead{tblBlue}{B. Quality repair and exact verification (2 pairs)}}\\
Quant./Prune/LR + self & \pillBlue{Q+ Low-rank fix} & \textbf{R}~LQER uses low-rank residuals to reduce quantization error & \cite{zhang2024lqer,saha2024compressing,cho2026preserve,liu2026armor}\\
\rowcolor{tblStripe}
Spec./Adaptive + self & \pillBlue{Q+ Self-verify} & \textbf{R}~LayerSkip verification raises ROUGE-2 from 0.012 to 0.078 & \cite{elhoushi2024layerskip,li2024eagle2}\\
\addlinespace[1.0pt]
\rowcolor{tblRoseLight}
\multicolumn{4}{l}{\PanelHead{tblRose}{C. Same-stage overlap, double lossy cuts, and system conflicts (5 pairs)}}\\
Quant./Prune/LR + Spec./Adaptive & \pillRose{$-$ Draft share $\uparrow$} & \textbf{I}~Faster target inference may raise draft share even as total time falls & \cite{lin2024awq,li2024eagle2}\\
\rowcolor{tblStripe}
Prompt/Vis. + Prompt/Vis. & \pillRose{$-$ Overlap cut} & \textbf{I}~Repeated pruning may discard useful tokens & \cite{zhang2025sparsevlm,chen2026v2drop,wang2026earlytom}\\
Prompt/Vis. + KV Cache & \pillRose{$-$ Double drop} & \textbf{I}~KV eviction can remove evidence left after prompt pruning & \cite{pan2024llmlingua,jiang2024longllmlingua}\\
\rowcolor{tblStripe}
Prompt/Vis. + Serving Sys. & \pillRose{$-$ Breaks prefix} & \textbf{I}~Prompt edits limit KV reuse beyond the unchanged prefix & \cite{jiang2024longllmlingua,zheng2024sglang}\\
KV Cache + KV Cache & \pillRose{$-$ Evict + quant} & \textbf{R}~Joint cuts can compound loss (SnapKV + 2-bit KIVI, $\approx35\to32$) & \cite{sharma2025minikv,liu2024kivi,ramachandran2026thinkv}\\
\bottomrule
\end{tabularx}
\TableNote{\textbf{R} marks a joint configuration evaluated in a cited study. \textbf{I} marks an interaction inferred from the component mechanisms. Each label applies to the example shown. Conflict indicates a risk of diminishing returns or quality loss under the stated conditions.}
\end{table*}

\subsection*{S2. System-Level Scaling Mechanics}
The following analysis links the serving limits in Section~\ref{sec:module_e2e} to the composition rules in Section~\ref{sec:hybrid} and derives the verification boundary in Fig.~\ref{fig:spec_batching}(b).

\subbar{tblAmber}{1. End-to-end speedup ceiling}
Under the additive request latency decomposition in Eq.~\eqref{eq:request_latency}, accelerating only stages occupying fraction $f$ of total latency while leaving the remaining $(1-f)$ unchanged imposes Amdahl's ceiling $s \le 1/(1-f)$, lowered further by any dequantization, routing, or compression overhead. When untouched feed-forward blocks or vision encoders dominate, an isolated kernel or layer speedup need not translate into the same gain at the request level. Table~\ref{tab:supp_anchors}, Panel~C compares speedups at different scopes. For example, InfLLM-V2 reports a $7.4\times$ kernel peak and a $2.32\times$ decode speedup in different settings. Only matched timings isolate the effect of untouched stages.

\subbar{tblTeal}{2. Stage orthogonality vs.\ redundant stacking}
When two optimizations compress \emph{disjoint} pipeline stages, the first reduction elevates the untouched stage's share of the remaining runtime, allowing the second cut to remove a larger fraction of what remains. If two methods save disjoint fractions $a,b>0$ of baseline latency ($a+b<1$) and retain both savings when combined, the joint speedup $1/(1-a-b+h)$ exceeds the product of individual speedups if and only if extra overhead $h$, normalized by baseline latency, satisfies $h<ab$. Conversely, stacking two methods on the \emph{same} stage acts on an already diminished residual and saturates rapidly once coordination overhead is added.

\subbar{tblBlue}{3. Roofline derivation of the speculative crossover in Fig.~\ref{fig:spec_batching}(b)}
Speculative decoding exploits the gap between memory bandwidth and arithmetic throughput during autoregressive decoding. Each decode step streams static model weights $m_w$ plus dynamic KV-cache bytes $n_b n c_{\rm kv}$ (determined by batch size $n_b$, context length $n$, and per-token KV size $c_{\rm kv}$) at memory bandwidth $\beta$, while verifying $k=\gamma+1$ positions per request executes $k n_b f_{\rm op}$ floating-point operations (with per-token compute $f_{\rm op}$) at peak compute $\pi_{\rm peak}$. At low concurrency, weight reads dominate and verifying multiple draft tokens costs nearly the same wall-clock time as decoding one token; as concurrency grows, verification compute scales with $k n_b$ and can become compute-bound. Net speedup also depends on acceptance and drafting cost. In long contexts, however, KV-cache memory traffic $n_b n c_{\rm kv}$ expands proportionally with batch size and pulls verification back toward the memory-bandwidth-bound regime; beyond $n^\star(\gamma)=k f_{\rm op}/[(\pi_{\rm peak}/\beta)\,c_{\rm kv}]$, verification remains bandwidth-bound for all batches in this model. Below $n^\star(\gamma)$, equating memory-transfer time and verification compute time yields the crossover batch size
\begin{equation}
n_b^\star(n)=\frac{m_w/\beta}{k f_{\rm op}/\pi_{\rm peak}-n c_{\rm kv}/\beta}.
\label{eq:s1_crossover}
\end{equation}
Using Eq.~\eqref{eq:s1_crossover} for Llama-3.1-8B in BF16 on an A100-80GB GPU ($\pi_{\rm peak}=312$\,TFLOP/s, $\beta=2.0$\,TB/s, $m_w=16.06$\,GB, $f_{\rm op}\approx 16.06$\,GFLOP/pos, $c_{\rm kv}=128$\,KiB/tok, and $\gamma{=}4$) gives $n_b^\star(0)\approx 31$ and a long-context asymptote at $n^\star(4)\approx 3.9\text{K}\approx 4\text{K}$ in Fig.~\ref{fig:spec_batching}(b). Compute per position is fixed. Capacity limits and draft costs are excluded.

\subsection*{S3. Cross-Family Interaction Reference}
Table~\ref{tab:matrix_justification} combines nine families into five groups plus serving systems (Fig.~\ref{fig:alloc_synergy}(b)). Its 20 active cells include five within-group pairs. Some reflect joint experiments and others reflect inferred interactions. Section~\ref{sec:hybrid} distinguishes thirteen \hiG{synergy pairs} coupling complementary latency or memory terms, two \hiB{repair and verification pairs} attaching low-rank residuals or parallel full-model verification before quality cliffs, and five \hiR{conflict pairs} capturing draft-share inflation, cascaded token loss, and prefix-cache invalidation.

\flushcolsend
\end{document}